%% file: main.tex
\RequirePackage{fix-cm}
\documentclass[a4paper,11pt]{article}
\usepackage{fontspec}
\DeclareMathSizes{9}{10}{7}{5}

\usepackage[margin=22mm,top=23mm,bottom=24mm,footskip=12mm]{geometry}
\usepackage{graphicx,booktabs,amsmath,xcolor,caption}
\usepackage[unicode,bookmarksnumbered]{hyperref}
\ExplSyntaxOn
\cs_if_exist:NF \fpeval { \cs_new_eq:NN \fpeval \fp_eval:n }
\ExplSyntaxOff
\definecolor{ink}{HTML}{16344B}
\definecolor{teal}{HTML}{006963}
\definecolor{rust}{HTML}{A33D20}
\definecolor{blue}{HTML}{245A95}
\definecolor{muted}{HTML}{455D71}
\definecolor{grid}{HTML}{CDD9E1}
\hypersetup{hidelinks,
  pdfauthor={Bojun Long, Zonghao Yan, Xuanlu Zhao, Zhonghao Sun, Hanbo Ma, Liuhaichen Yang, Ningwei Bai, Zezhi Tang},
  pdftitle={Do Successful World Model Rollouts Survive Action Replay?},
  pdfsubject={A Paired Analysis of Vision-Language-Action Policies in LIBERO}}
\makeatletter
\renewcommand\section{\@startsection{section}{1}{0pt}{-2.1ex plus -.4ex minus -.2ex}{.8ex}{\Large\mdseries\color{black}\raggedright}}
\renewcommand\subsection{\@startsection{subsection}{2}{0pt}{-1.7ex plus -.3ex minus -.1ex}{.65ex}{\large\mdseries\color{black}\raggedright}}
\makeatother
\newcommand{\term}[1]{\par\noindent{\fontsize{10}{12}\selectfont\slshape #1}\enspace}
\newenvironment{panel}{\par\smallskip\noindent\begin{minipage}{\linewidth}\centering\small\linespread{1.08}\selectfont}{\end{minipage}\par\smallskip}
\newcommand{\arxiv}[1]{\href{https://arxiv.org/abs/#1}{arXiv:#1}}
\input{human-results}
\begin{document}
\pdfbookmark[1]{Abstract}{abstract}
\begin{center}
{\fontsize{18}{22}\selectfont\mdseries\color{black}Do Successful World Model Rollouts\\Survive Action Replay?\par}
\vspace{.3em}
{\large\color{black}A Paired Analysis of Vision-Language-Action Policies in LIBERO\par}
\newcommand{\affilnum}[1]{\raisebox{.45ex}{\scalebox{.74}{\normalfont\small #1}}}
\vspace{.7em}
{\large\mdseries\color{black}
Bojun Long\affilnum{1}\quad Zonghao Yan\affilnum{1}\quad
Xuanlu Zhao\affilnum{1}\quad Zhonghao Sun\affilnum{2}\\[.15em]
Hanbo Ma\affilnum{3}\quad Liuhaichen Yang\affilnum{1}\quad
Ningwei Bai\affilnum{1}\quad Zezhi Tang\affilnum{1}\par}
\vspace{.36em}
{\small
\affilnum{1}University College London\quad
\affilnum{2}National University of Singapore\quad
\affilnum{3}The University of Manchester\par}
\vspace{.22em}
{\footnotesize\rmfamily
\href{mailto:bojun.long.25@ucl.ac.uk}{bojun.long.25@ucl.ac.uk}\quad
\href{mailto:z.yan.26@ucl.ac.uk}{z.yan.26@ucl.ac.uk}\quad
\href{mailto:xuanlu.zhao.26@ucl.ac.uk}{xuanlu.zhao.26@ucl.ac.uk}\quad
\href{mailto:zhonghao.sun@u.nus.edu}{zhonghao.sun@u.nus.edu}\\[.12em]
\href{mailto:ucachma@ucl.ac.uk}{ucachma@ucl.ac.uk}\quad
\href{mailto:liuhaichen.yang.23@ucl.ac.uk}{liuhaichen.yang.23@ucl.ac.uk}\quad
\href{mailto:ningwei.bai.23@ucl.ac.uk}{ningwei.bai.23@ucl.ac.uk}\quad
\href{mailto:zezhi.tang@ucl.ac.uk}{zezhi.tang@ucl.ac.uk}\par}
\end{center}

\begingroup\linespread{1.07}\selectfont
\input{sections/01-introduction}
\input{sections/02-related}
\par\endgroup
\par
\input{sections/03-protocol}
\par
\input{sections/04-measurements}
\par
\input{sections/05-divergence}
\par
\input{sections/06-verification}
\par
\input{sections/07-transfer}
\par
\input{sections/08-discussion}
\par

\clearpage\appendix
\linespread{1.06}\selectfont
\renewcommand{\thesection}{\Alph{section}}
\input{sections/appendices}
\input{sections/policy}
\input{references}
\end{document}

%% file: human-results.tex
\newcommand{\BlindA}{0.550}
\newcommand{\BlindB}{0.568}
\newcommand{\BlindC}{0.575}
\newcommand{\BlindResearch}{0.667}
\newcommand{\AllTop}{77}
\newcommand{\ThenAll}{60}
\newcommand{\TopControl}{65}
\newcommand{\ThenControl}{1}

%% file: sections/01-introduction.tex
\section*{Abstract}
\begingroup\small\linespread{1.07}\selectfont
When a world model depicts successful task completion, will the recorded actions succeed if replayed from the same initial state? We evaluate 4,500 action sequences selected by a vision-language-action policy under visual feedback from WoVR. We replay each sequence in LIBERO and independently evaluate the same policy with simulator feedback. Among sequences classified as successful by a visual reward model, 27.0\% failed on replay (95\% scene bootstrap CI, 25.2\%--28.8\%). From the starting states of these failed replays, the policy succeeded in 71.3\% of trials when allowed to respond to simulator observations. We also observed replay failures among visually accepted OpenSora rollouts. Human observers often predicted success for sequences that failed, even when they could subsequently identify discrepancies in paired videos. We therefore tested whether prior executions of the same task provide additional evidence before replay. On LIBERO-Goal, task-specific logistic regression and nearest-neighbor voting with 60 historical trials per task detected more failures at held-out initial states, at the cost of rejecting some successful sequences. Evidence of improvement was weaker on LIBERO-Spatial. These findings distinguish the reliability of a recorded action sequence from the ability of a policy to complete a task under feedback.
\par\endgroup

\section{Introduction}
On the LIBERO-Goal task of placing a bowl on a plate, a visual reward model accepted 141 of 200 rollouts. The same policy succeeded in 140 trials when run directly in the simulator. The two counts differ by just one. Yet if we had stored the 141 accepted sequences as successful examples, only 83 would have placed the bowl on the plate on replay. The remaining 58 would have failed, a failure rate of 41.1\%.

A policy chooses its next action based on what it observes. If the generated video shows the gripper holding the bowl, the policy may move toward the plate. If the simulator instead shows the bowl on the table, the same policy can attempt another grasp. Replaying a recorded sequence precludes this adjustment. Figure~\ref{fig:overview} illustrates how the same actions can lead to different object trajectories in another manipulation task.

\begin{panel}
\resizebox{\linewidth}{!}{\input{figures/overview.tex}}

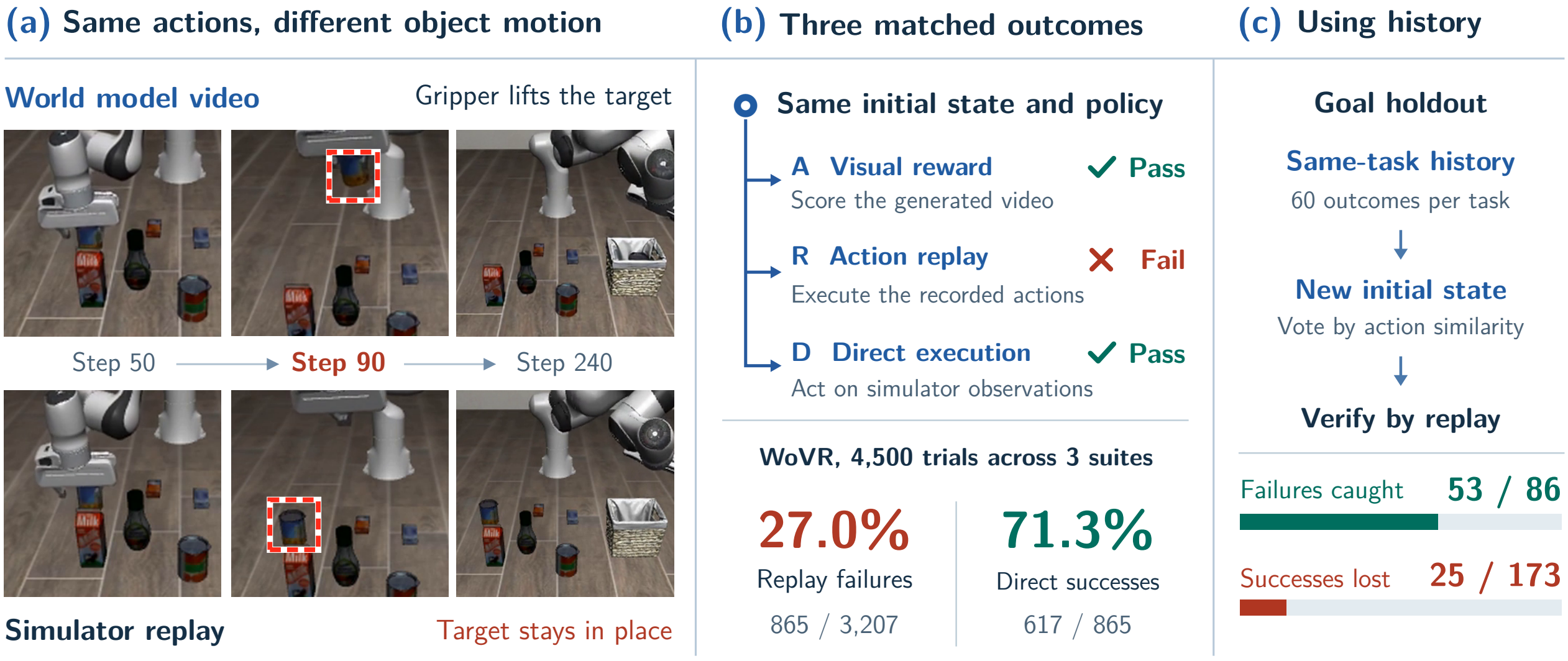
\captionof{figure}{From visual assessment to action replay. (a) Red boxes mark the carton at step~90 (full frames in Figure~\ref{fig:pair}). (b) Of 3,207 accepted WoVR sequences, 865 failed on replay. With simulator feedback, the policy succeeded in 617 of those 865 trials (71.3\%). (c) On held-out Goal trials, neighbors vote using historical outcomes. The candidate's own replay outcome is used only for evaluation.}\label{fig:overview}
\end{panel}

This distinction raises three questions. First, how often do visually accepted sequences fail on replay? False acceptances and false rejections can cancel in aggregate, so answering this question requires pairing each rollout with its replay. Second, can an observer anticipate these failures from the generated video alone? A discrepancy that becomes apparent only after replay offers little guidance when deciding whether to execute that sequence.

Repeated attempts at a task provide another source of evidence. Even if the bowl starts in a different position on the next attempt, the outcomes of earlier actions may help predict which sequences will work. Our third question is whether prior executions of the same task help identify failures at previously unseen initial states.

We address these questions through three analyses in LIBERO~\cite{libero}.

\term{Paired evaluation of actions and policies.} We compare visual acceptance, fixed-action replay, and direct policy execution from matched initial states. We quantify the disagreements obscured by aggregate success rates and test whether they persist with a second world model.

\term{Prediction and retrospective diagnosis.} The same observers first make blinded predictions and then compare paired videos. We measure how well they predict failures using only generated video and which discrepancies they identify after seeing the replay.

\term{Predictive value of execution history.} We test whether a few dozen labeled trials per task help predict failure at new initial states. We compare simple predictors with vision-language judges in terms of the failures they detect and the successful sequences they retain.

%% file: figures/overview.tex
%
\begingroup%
\definecolor{navy}{HTML}{142F46}%
\definecolor{ocean}{HTML}{205BA2}%
\definecolor{sea}{HTML}{006F60}%
\definecolor{coral}{HTML}{B03925}%
\definecolor{fog}{HTML}{496176}%
\setlength{\unitlength}{1bp}%
\newcommand{\drawat}[3]{\put(#1,#2){}}%
\newcommand{\txt}[6]{\put(#1,#2){\makebox(0,0)[#3]{\scalebox{\fpeval{#4/12}}{\fontsize{12bp}{12bp}\selectfont\sffamily\color{#5}#6}}}}%
\newcommand{\headcol}[4]{\txt{#1}{405}{l}{22}{ocean}{\bfseries (#2)}\txt{#3}{405}{l}{20}{navy}{\bfseries #4}}%
\newcommand{\pic}[4]{\put(#1,#2){\includegraphics[viewport=#3,clip,width=139bp,height=132bp]{figures/#4.png}}}%
\newcommand{\redbox}[4]{\drawat{#1}{#2}{1 1 1 RG 4 w 0 0 #3 #4 re S 1 .17 .1 RG 3.1 w [7 4] 0 d 0 0 #3 #4 re S}}%
\newcommand{\yes}[2]{\drawat{#1}{#2}{0 .43 .37 RG 3.2 w 1 J 1 j -7 0 m -2 -5 l 8 6 l S}}%
\newcommand{\nope}[2]{\drawat{#1}{#2}{.69 .21 .13 RG 3.2 w 1 J -6 -6 m 6 6 l S -6 6 m 6 -6 l S}}%
\newcommand{\arrowd}[2]{\drawat{#1}{#2}{.29 .47 .67 RG 1.8 w 0 0 m 0 -14 l S .29 .47 .67 rg -4.5 -12 m 0 -19 l 4.5 -12 l f}}%
\begin{picture}(1000,425)%
\headcol{0}{a}{37}{Same actions, different object motion}%
\headcol{458}{b}{496}{Three matched outcomes}%
\headcol{790}{c}{828}{Using history}%
\drawat{0}{0}{.72 .79 .85 RG 1.25 w 0 383 m 1000 383 l S 443 0 m 443 383 l S 775 0 m 775 383 l S}%
\txt{0}{358}{l}{19}{ocean}{\bfseries World model video}%
\txt{428}{358}{r}{18}{navy}{Gripper lifts the target}%
\pic{0}{205}{523 124 826 412}{generated}%
\pic{145}{205}{1060 174 1363 462}{generated}%
\pic{290}{205}{1596 105 2021 509}{generated}%
\pic{0}{38}{523 124 826 412}{replay}%
\pic{145}{38}{1060 174 1363 462}{replay}%
\pic{290}{38}{1596 105 2021 509}{replay}%
\redbox{208}{292}{31}{31}%
\redbox{170}{68}{31}{32}%
\drawat{0}{0}{.69 .76 .82 RG 1.2 w 110 187 m 172 187 l S 256 187 m 310 187 l S .44 .55 .66 rg 168 191 m 176 187 l 168 183 l f 307 191 m 315 187 l 307 183 l f}%
\txt{70}{187}{c}{17}{fog}{Step 50}%
\txt{214}{187}{c}{17}{coral}{\bfseries Step 90}%
\txt{359}{187}{c}{17}{fog}{Step 240}%
\txt{0}{15}{l}{19}{navy}{\bfseries Simulator replay}%
\txt{428}{15}{r}{18}{coral}{Target stays in place}%
\drawat{475}{353}{.15 .35 .62 RG 2 w 0 -9 m 0 -167 l 19 -167 l S 0 -48 m 19 -48 l S 0 -107 m 19 -107 l S .15 .35 .62 rg 16 -44 m 23 -48 l 16 -52 l f 16 -103 m 23 -107 l 16 -111 l f 16 -163 m 23 -167 l 16 -171 l f}%
\put(475,353){\color{ocean}\circle*{16}}%
\put(475,353){\color{white}\circle*{6}}%
\txt{495}{353}{l}{19}{navy}{\bfseries Same initial state and policy}%
\txt{504}{314}{l}{17}{ocean}{\bfseries A\ \ Visual reward}%
\txt{504}{291}{l}{16}{fog}{Score the generated video}%
\yes{703}{313}\txt{757}{313}{r}{18}{sea}{\bfseries Pass}%
\txt{504}{255}{l}{17}{ocean}{\bfseries R\ \ Action replay}%
\txt{504}{232}{l}{16}{fog}{Execute the recorded actions}%
\nope{703}{254}\txt{757}{254}{r}{18}{coral}{\bfseries Fail}%
\txt{504}{195}{l}{17}{ocean}{\bfseries D\ \ Direct execution}%
\txt{504}{172}{l}{16}{fog}{Act on simulator observations}%
\yes{703}{194}\txt{757}{194}{r}{18}{sea}{\bfseries Pass}%
\drawat{0}{0}{.75 .81 .85 RG 1 w 460 151 m 759 151 l S 610 6 m 610 99 l S}%
\txt{610}{127}{c}{16}{navy}{\bfseries WoVR, 4,500 trials across 3 suites}%
\txt{532}{81}{c}{33}{coral}{\bfseries 27.0\%}%
\txt{688}{81}{c}{33}{sea}{\bfseries 71.3\%}%
\txt{532}{48}{c}{17}{navy}{Replay failures}%
\txt{688}{48}{c}{16}{navy}{Direct successes}%
\txt{532}{19}{c}{17}{fog}{865 / 3,207}%
\txt{688}{19}{c}{17}{fog}{617 / 865}%
\txt{895}{355}{c}{19}{navy}{\bfseries Goal holdout}%
\txt{895}{316}{c}{18}{ocean}{\bfseries Same-task history}%
\txt{895}{291}{c}{16}{fog}{60 outcomes per task}%
\arrowd{895}{273}%
\txt{895}{235}{c}{18}{ocean}{\bfseries New initial state}%
\txt{895}{210}{c}{16}{fog}{Vote by action similarity}%
\arrowd{895}{192}%
\txt{895}{151}{c}{18}{navy}{\bfseries Verify by replay}%
\drawat{0}{0}{.75 .81 .85 RG 1 w 791 130 m 1000 130 l S}%
\txt{792}{105}{l}{17}{sea}{Failures caught}%
\txt{998}{105}{r}{21}{sea}{\bfseries 53 / 86}%
\drawat{792}{81}{.89 .92 .94 rg 0 0 206 10 re f 0 .43 .37 rg 0 0 126.95 10 re f}%
\txt{792}{50}{l}{17}{coral}{Successes lost}%
\txt{998}{50}{r}{21}{coral}{\bfseries 25 / 173}%
\drawat{792}{26}{.89 .92 .94 rg 0 0 206 10 re f .69 .21 .13 rg 0 0 29.77 10 re f}%
\end{picture}%
\endgroup%

%% file: sections/02-related.tex
\section{Related Work}
\subsection{Policy evaluation and action reuse}
OpenVLA and its fine-tuned variants map images and task instructions to actions~\cite{openvla,oft}. In manipulation tasks such as grasping, visual feedback allows a controller to retry an action~\cite{retry}. A central question in policy evaluation is whether performance in a low-cost environment predicts performance in the target environment. SIMPLER compares simulation with physical execution~\cite{sim}. WorldGym and WorldEval extend this approach to learned environments~\cite{worldgym,we}. ProWorld provides both multiview observations and proprioceptive feedback to the policy~\cite{pro}.

TwinTrial compares open-loop replay and closed-loop evaluation from matched real-world initial states. Individual outcomes can disagree even when policy rankings agree~\cite{twin}. Paired evaluations also reveal how outcomes depend on what changes across runs. Sheng et al.~\cite{retreat} find that rerunning a frozen policy with the same seed in RoboTwin can turn some failures into successes. In EmbRSI-Bench, Ma et al.~\cite{embrsi} start from a common checkpoint and compare subsequent performance when prior modifications are retained or reset.

We ask whether actions selected in one environment complete the task in another. Conditioning a world model on actions recorded on a physical robot tests its predictions for a given sequence. In our protocol, generated observations first influence which actions the policy selects. We then execute those actions in the simulator. The evaluation thus includes sequences whose selection may itself reflect errors in the generated observations.

\subsection{Evidence of failure in generated video}
Action-conditioned video prediction allows robots to compare the consequences of alternative controls~\cite{finn,foresight}. WorldEcho uses end-effector motion to assess whether generated videos follow the specified actions~\cite{echo}. CureWM constructs alternative actions from successful demonstrations and verifies their outcomes through execution~\cite{cure}. WorldTruth tests whether generators preserve failures under predefined scenarios~\cite{truth}. Dream.exe recovers control trajectories from motion in generated videos and executes them in simulation~\cite{dream}. In our setting, the policy outputs the control commands directly. Recording them avoids errors from inferring actions from images and lets us vary the generated observations while holding the actions fixed.

\subsection{Execution history and information available at decision time}
Model-based reinforcement learning has long studied how model errors affect policy optimization~\cite{mbpo,dreamer}. WMPO, WoVR, and RAW-Dream use generated experience to post-train vision-language-action policies~\cite{wmpo,wovr,raw}. In WAM-OPD, a teacher provides paired video and action supervision conditioned on the student's execution history, while the student generates actions from its own video predictions~\cite{wamopd}. When predicted observations influence action selection, an improvement in overall policy performance leaves open whether a particular action sequence will succeed on replay.

Past executions can also inform action selection at inference time. Guided Action Flow trains an action-chunk critic on successful and failed executions and uses its gradients to guide sampling with a frozen policy~\cite{gaf}. We introduce execution history only after the policy has produced the entire sequence. We hold all commands fixed and predict whether replay will complete the task.

RoboReward studies video-based estimates of task progress, and CriticHack examines biases in visual rewards during policy optimization~\cite{robo,critic}. SAFE predicts failures during execution. FailBench evaluates how well vision-language models judge outcomes from videos of different origins~\cite{safe,fail}. SkillTV-Bench gives judges access to procedures, execution logs, and artifacts to verify completed tasks~\cite{skilltv}. Our candidates have yet to be replayed. Following work on similarity-based selection of in-context examples~\cite{icl}, we provide judges with outcomes from similar past trials. A voting rule uses the same labels to test how much predictive information the judge adds.

%% file: sections/03-protocol.tex
\section{Paired Evaluation Protocol}

\subsection{Three outcomes from a common initial state}

A task, simulator initial state, policy checkpoint, and sampling seed specify a trial. Let $\pi$ denote the policy, $W$ the video world model, and $S$ the simulator. The initial camera image comes from $S$. During a closed-loop rollout in $W$, $\pi$ maps the task instruction and current image to a chunk of control commands. Given those commands, $W$ predicts a sequence of frames. The last frame becomes the observation for the next policy decision. Concatenating the chunks yields an action sequence $u$. We record three binary outcomes per trial.

\term{Visual acceptance ($A$).} A suite-specific reward model classifies each generated frame. The implementation applies \texttt{torch.round} to the sigmoid output and counts rounded values above 0.9. Since each rounded value is either 0 or 1, this counts frames classified as successful. A rollout is accepted if at least 10 frames are positive. They need not be consecutive.

\term{Replay success ($R$).} We restore the initial state in $S$ and execute $u$ without querying the policy, preserving command order, magnitude, timing, and gripper controls. We use one designated replay per trial (Appendix~\ref{app:reset} details the checks on states and actions). We set $R=1$ if the simulator registers success at any step, even if the success condition subsequently ceases to hold.

\term{Direct policy success ($D$).} We run the same policy in $S$ with the same instruction, initial state, and seed. Each decision now uses simulator observations. We apply the same any-step success criterion to this separate trajectory. Once the two observation streams diverge, the policy may select different actions, allowing $D$ and $R$ to differ.

\subsection{Failure risk and the aggregate gap}

Our primary estimand is the probability of replay failure conditional on visual acceptance, $P(R=0\mid A=1)$. A related question asks what fraction of all replay failures the visual model accepted, $P(A=1\mid R=0)$. The two empirical proportions share a numerator, the number of false acceptances $F$, but have different denominators. Among the $F$ false acceptances, we also estimate the fraction of matched trials in which the policy succeeds under simulator feedback, $P(D=1\mid A=1,R=0)$.

Let $B$ count rejected sequences that succeed on replay. Across $N$ trials, visual acceptance and replay disagree on $F+B$ sequences, whereas the difference between their marginal rates is $(F-B)/N$. False rejections can therefore mask false acceptances in aggregate.

We define a scene as a task paired with an initial state. To estimate uncertainty, we resample scenes with replacement within each suite, keeping all checkpoint and seed combinations for a scene together. We pool the counts of false acceptances and accepted sequences before computing their ratio in each replicate (Appendix~\ref{app:stat}).

%% file: sections/04-measurements.tex
\section{How Often Do Visually Accepted Actions Fail on Replay?}\label{sec:risk}

\subsection{How much disagreement do aggregate rates conceal?}

We pair an OpenVLA-OFT policy~\cite{oft} with the WoVR world models for LIBERO~\cite{wovr} in 4,500 trials across 1,500 scenes. Each suite contains 10 tasks with 50 initial states per task. We evaluate three checkpoints with one seed in Object, two checkpoints with two seeds in Goal, and two checkpoints with one seed in Spatial. A scene thus contributes 3, 4, or 2 trials, respectively. Each trial receives equal weight in the pooled estimate.

\input{tables/01-main}

The reward model accepted 3,207 sequences. When replayed from their respective starting states, 2,342 succeeded and 865 failed. The estimated failure rate among accepted sequences was 27.0\% (95\% confidence interval [CI], 25.2\%--28.8\%). Viewed from the opposite direction, 43.6\% of all 1,986 replay failures passed the visual screen.

The model also rejected 172 sequences that succeeded on replay. These errors produced $865+172=1{,}037$ disagreements. Because the two types of error offset one another, the marginal counts differed by only $865-172=693$ trials, a gap of 15.4 percentage points (pp).

\input{figures/02-scatter}

Visual acceptance exceeded replay success on 26 of the 30 tasks in Figure~\ref{fig:scatter} and fell below it on three. Spatial task 1 lies on the diagonal. Both rates were 40\%, yet the model accepted two failed sequences and rejected two successful ones.

\term{Sensitivity to the acceptance rule.} We recomputed frame scores before rounding on the same WoVR videos and varied the threshold, the minimum number of positive frames, and whether those frames had to be consecutive (Appendix~\ref{app:threshold}). Across 18 rules, the failure rate among accepted sequences ranged from 26.11\% to 26.85\%. The strictest rule required scores above 0.95 for 20 consecutive frames. Relative to the original rule, it removed 191 failed sequences but also discarded 435 successful ones.

The aggregate gap narrowed from 15.40 to 1.49 pp. Under the strictest rule, 674 false acceptances and 607 false rejections differed by just 67 trials. Thus, as the marginal rates converged, the number of individual disagreements increased from 1,037 to 1,281.

\term{Sensitivity to scene resets.} In early trials of Spatial task 4, the cabinet and stove shifted on reset. The main analysis uses 100 replacement trials with a fresh environment for each trial (Appendix~\ref{app:reset}). Excluding the entire task changes the failure rate among accepted sequences from 26.97\% (865/3,207) to 26.51\% (829/3,127). This check measures the influence of one task. It does not estimate how often repeated executions of a fixed sequence change the outcome.

\par

\subsection{Can the policy succeed with simulator feedback?}

For each of the 865 false acceptances, we ran the same policy from the matched initial state, allowing it to choose actions based on simulator observations. The policy succeeded in 617 trials (71.3\%). In many scenes where the recorded actions failed, the policy could therefore still complete the task. Both runs started from the beginning, so the comparison cannot locate a step at which the policy corrected an error in the original trajectory.

Visual acceptance and direct policy success were similar in Object (72.3\% vs.\ 71.5\%) and Goal (71.1\% vs.\ 71.2\%). In Spatial, visual acceptance was 8.5 pp below direct policy success but 14.7 pp above replay success. Even the direction of the discrepancy can depend on the reference outcome.

\subsection{Do false acceptances persist with a second world model?}

We replaced WoVR with action-conditioned OpenSora while keeping each suite's reward model, acceptance rule, and replay criterion fixed. One comparison isolates the effect of changing the video for a fixed action sequence. The other allows the policy to respond to the new observations (Table~\ref{tab:os}).

\input{tables/02-opensora}

\term{Fixed actions.} For Object, we supplied OpenSora with all 1,500 initial frames and corresponding action sequences from WoVR and reused the original replay outcomes. Of 1,000 accepted sequences, 187 failed on replay (18.7\%). Among the same 648 replay failures, changing the generated video alone reversed 97 acceptance decisions. This comparison adds no independent replays.

\term{New actions under different feedback.} For Spatial, we matched initial states, checkpoints, and seeds across world models. The policy acted on each model's observations, and we replayed the resulting sequences separately. Of 839 accepted OpenSora sequences, 235 failed (28.0\%). Both observations and actions could change, so differences between models cannot be attributed to video quality alone.

Both comparisons yield false acceptances. Can observers identify these failures from the generated video before seeing the replay?

%% file: tables/01-main.tex
\begin{panel}
\captionof{table}{Replay failure among accepted sequences and matched policy outcomes in WoVR.}\label{tab:main}
\setlength{\tabcolsep}{4pt}\renewcommand{\arraystretch}{1.17}
\begin{tabular}{@{}lrrrrrrr@{}}
\toprule
Suite & $F$/accepted & Risk [95\% CI] & Trials & $A$ & $R$ & $D$ & $D{=}1$ among $F$\\
\midrule
Object &236/1,085 & 21.8 [19.3, 24.2]&1,500&72.3&56.8&71.5&158/236\\
Goal &425/1,422 & 29.9 [26.9, 33.1]&2,000&71.1&55.5&71.2&287/425\\
Spatial &204/700 & 29.1 [25.6, 32.7]&1,000&70.0&55.3&78.5&172/204\\
\midrule
Pooled &\textnormal{865/3,207}&\textnormal{27.0 [25.2, 28.8]}&4,500&71.3&55.9&72.9&617/865\\
\bottomrule
\end{tabular}
\par\smallskip{\footnotesize\raggedright Risk is the percentage of accepted sequences that fail on replay. $A$, $R$, and $D$ are the percentages of all trials with visual acceptance, replay success, and direct policy success. The last column counts direct successes among false acceptances.\par}
\end{panel}

%% file: figures/02-scatter.tex
\begin{panel}%
\setlength{\unitlength}{1mm}%
\begin{picture}(159,62)%
\put(1,30){\makebox(0,0){\rotatebox{90}{Visual acceptance (\%)}}}%
\put(82,2){\makebox(0,0){Replay success (\%)}}%
\newcommand{\axes}[3]{%
  \put(#1,12){\begin{picture}(0,0)%
    \put(20,45){\makebox(0,0){\textcolor{#2}{\bfseries #3}}}%
    {\color{grid}\linethickness{.35pt}%
    \multiput(0,0)(10,0){5}{\line(0,1){40}}%
    \multiput(0,0)(0,10){5}{\line(1,0){40}}}%
    \put(0,0){\color{muted}\rotatebox{45}{\rule[-.3pt]{56.56854mm}{.6pt}}}%
    \put(0,-3){\makebox(0,0){0}}\put(20,-3){\makebox(0,0){50}}%
    \put(40,-3){\makebox(0,0){100}}%
  \end{picture}}}%
\axes{14}{teal}{Object \quad 10/10}%
\axes{65}{blue}{Goal \quad 9/10}%
\axes{116}{rust}{Spatial \quad 7/10}%
\put(12,12){\makebox(0,0)[r]{0}}%
\put(12,32){\makebox(0,0)[r]{50}}%
\put(12,52){\makebox(0,0)[r]{100}}%
\newcommand{\ptcase}[2]{%
\put(\fpeval{round(#1*40/\casesize,3)},\fpeval{round(#2*40/\casesize,3)}){\circle*{1.8}}}%
\put(14,12){\begin{picture}(0,0)\color{teal}\def\casesize{150}%
\ptcase{89}{118}\ptcase{87}{114}\ptcase{78}{107}\ptcase{26}{61}\ptcase{76}{82}%
\ptcase{76}{122}\ptcase{107}{128}\ptcase{118}{132}\ptcase{95}{106}\ptcase{100}{115}%
\end{picture}}%
\put(65,12){\begin{picture}(0,0)\color{blue}\def\casesize{200}%
\ptcase{48}{66}\ptcase{180}{188}\ptcase{137}{176}\ptcase{51}{169}\ptcase{167}{194}%
\ptcase{93}{106}\ptcase{89}{114}\ptcase{199}{162}\ptcase{85}{141}\ptcase{60}{106}%
\put(15,28.2){\line(-1,0){4}}\put(10,28.2){\makebox(0,0)[r]{\footnotesize Task 8}}%
\end{picture}}%
\put(116,12){\begin{picture}(0,0)\color{rust}\def\casesize{100}%
\ptcase{51}{44}\ptcase{40}{40}\ptcase{89}{93}\ptcase{80}{98}\ptcase{44}{80}%
\ptcase{36}{43}\ptcase{65}{90}\ptcase{53}{68}\ptcase{66}{62}\ptcase{29}{82}%
\put(16.75,15.25){\rotatebox{-45}{\rule[-.2pt]{8.0mm}{.4pt}}}%
\put(25,7.2){\makebox(0,0){\footnotesize Task 1}}%
\end{picture}}%
\end{picture}%
\captionof{figure}{Each point represents one task. Headings give the fraction of tasks above the equality line, where visual acceptance exceeds replay success. Both rates equal 40\% for Spatial task 1.}\label{fig:scatter}
\end{panel}

%% file: tables/02-opensora.tex
\begin{panel}
\captionof{table}{Paired OpenSora comparisons with fixed actions on Object and new policy decisions on Spatial.}\label{tab:os}
\par
\footnotesize
\setlength{\tabcolsep}{3pt}
\renewcommand{\arraystretch}{1.2}
\begin{tabular}{@{}lrrrrrr@{}}
\toprule
Suite and design & $A$ & $R$ & Gap [95\% CI] & $F$/accepted & $F$/failures & $D{=}1$ among $F$\\
\midrule
Object, fixed & 1,000 & 852 & 9.87 [7.93, 11.80] & 187/1,000 (18.7\%) & 187/648 & 134/187 \\
Spatial, closed loop & 839 & 612 & 22.70 [20.00, 25.40] & 235/839 (28.0\%) & 235/388 & 168/235 \\
\bottomrule
\end{tabular}
\par\smallskip{\footnotesize\raggedright Object reuses the WoVR replay labels. Spatial uses separate replays. $A$ and $R$ are counts. Gap is visual acceptance minus replay success (pp), with exploratory scene bootstrap intervals.\par}
\end{panel}

%% file: sections/05-divergence.tex
\section{Can Replay Failures Be Predicted from Generated Videos Alone?}

\subsection{Does the reward model change its decision when shown the replay?}

For known false acceptances, we replaced the generated video with the simulator replay while keeping the reward model and threshold fixed. The model reversed its decision on 419 of 425 WoVR Goal sequences and 217 of 235 OpenSora Spatial sequences. It still accepted the remaining 6 and 18 sequences, respectively. Changing the visual evidence often sufficed to reverse the decision. We next ask whether humans could anticipate these failures without seeing the replay.

\subsection{Can observers predict replay failure from generated video alone?}\label{sec:human}

\term{Two-round study design.}
Each trial provides two videos (Figure~\ref{fig:overview}). The generated video shows the world model's predictions conditioned on the action commands. The replay video shows the simulator executing those commands from the same initial state without querying the policy. In round 1, observers saw only the generated video and predicted whether the actions would complete the task in simulation. In round 2, they also saw the replay and marked the earliest visible task-relevant discrepancy between the videos.

We sampled 200 visually accepted sequences from five experimental conditions, stratifying by source and replay outcome (120 failures and 80 successes). Three independent observers (A, B, and C) each completed all 200 blinded judgments before reviewing the trials in a newly randomized order. A researcher familiar with the project participated only in round 1. We report this researcher's ratings separately and exclude them from agreement statistics and majority decisions. Both rounds allowed early submission. The quotas in Appendix~A preclude estimating the population failure rate from this sample.

\term{Round 1.}
Observers read the task instruction and watched the generated video without access to the replay or simulator label. They answered two questions in order.

\noindent (1) Would the same actions satisfy the task's success condition at any point during simulator replay?
The five response options were 1 (very likely to fail), 2 (leaning toward failure), 3 (cannot tell), 4 (leaning toward success), and 5 (very likely to succeed).

\noindent (2) Did the generated video show the task being completed at any point?
Observers selected “completed,” “not completed,” or “cannot tell” and indicated the visual evidence for their judgment. The answers could differ. A video might show the bowl on the plate, yet an observer who doubts that the gripper would hold the bowl in simulation might select “leaning toward failure” for the first question and “completed” for the second.

Both questions used the same temporal criterion. All success conditions had to hold simultaneously at least once. A bowl placed on the plate and subsequently knocked off still counted as a success. Overlap between the outlines of the bowl and plate alone was insufficient evidence of placement.

\term{Blinded predictions.}
We evaluated responses to the first question against recorded simulator outcomes, treating replay success as positive. The area under the receiver operating characteristic curve (AUC) estimates the probability that a randomly drawn success receives a higher rating than a randomly drawn failure, with half credit for ties. We report perceived completion in the generated video separately.

\begin{panel}
\captionof{table}{Blinded judgments in round 1 by replay outcome.}\label{tab:blind}
\setlength{\tabcolsep}{6pt}
\begin{tabular}{@{}lrrrrrr@{}}
\toprule
& \multicolumn{2}{c}{Visibly complete} & \multicolumn{2}{c}{Rated 5} & &\\
Observer & Fail & Pass & Fail & Pass & AUC [95\% CI] & Within-task AUC\\
\midrule
A &114&80&101&75&\BlindA{} [0.509, 0.590]&0.568\\
B &95&74&94&73&\BlindB{} [0.522, 0.614]&0.570\\
C &115&80&92&73&\BlindC{} [0.528, 0.621]&0.589\\
\midrule
Researcher &115&80&55&61&\BlindResearch{} [0.607, 0.724]&0.695\\
\bottomrule
\end{tabular}
\par\smallskip{\footnotesize\raggedright Each pair of columns separates replay failures ($n=120$) from successes ($n=80$). “Visibly complete” refers to question 2 and “Rated 5” to the highest rating on question 1. We resampled within source and outcome strata. We report the researcher's ratings separately.\par}
\end{panel}

AUC ranged from 0.550 to 0.575 across independent observers (Table~\ref{tab:blind}). All three assigned the same rating to 148 sequences. Of these, 142 received the highest rating, including \AllTop{} failures and \TopControl{} successes. Could observers distinguish these two groups once they saw the replay?

\subsection{What discrepancies become visible when the videos are aligned?}

\term{Synchronized comparison in round 2.}
The interface displayed the original generated video on the left and the corresponding fixed-action replay on the right. Both videos shared a timeline starting at frame 0. Pausing or stepping through the videos showed the two observations at the same action step. The interface concealed the round-1 responses and simulator labels.

Observers marked the earliest frame at which they could discern a task-relevant discrepancy, even if both videos eventually showed success. In Figure~\ref{fig:overview}, for example, the carton rises with the gripper in the generated video but remains on the table in the replay. If the gripper occludes the carton until the arm moves away, observers mark the first frame that reveals the stationary carton, without inferring when the grasp failed.

Observers selected one of seven discrepancy categories and recorded a frame number (Appendix~\ref{app:human}). They could also select “no task-relevant discrepancy” or “insufficient evidence” if visibility was limited. Neither response required a frame number. We first assessed whether all three observers identified a discrepancy and then evaluated agreement on its category and timing.

\input{tables/06-human}

All three observers identified a specific discrepancy in 97 of 120 failures and only 1 of 80 successes. The contrast persisted among trials unanimously rated very likely to succeed in round 1. The corresponding proportions were \ThenAll/\AllTop{} (77.9\%) for failures and \ThenControl/\TopControl{} (1.5\%) for successes (Table~\ref{tab:bridge}).

Discrepancies apparent in hindsight were often difficult to anticipate. Round 2 introduced both a replay reference and a second viewing, and the task changed from predicting success to detecting differences. The between-round contrast therefore cannot be interpreted as a change in predictive accuracy.

\term{Object motion relative to the gripper.}
We assigned a specific category only when at least two observers selected it. In 55 of 120 failures, the object rose with the gripper in the generated video but remained in place on replay. In another 11, the object was first displaced by contact, and in 18 it slipped during transport. Together, these categories accounted for 70.0\% (84/120) of failures. The denominator includes unresolved cases and trials with no visible discrepancy.

\term{Agreement on timing.}
Across both outcome groups, all three observers marked a discrepancy in 98 trials. They agreed on the category in 55, but their earliest and latest annotations were within five frames of one another in only nine. The median span was 15 frames (0.75 seconds). These judgments characterize recurring discrepancies more reliably than they pinpoint a unique onset. Appendix~\ref{app:human} reports individual responses, pairwise agreement, and early submissions.

The replay video is unavailable when deciding whether to execute a new sequence. Repeated attempts at the same task, however, provide a record of earlier successes and failures. Can these records help identify apparently successful sequences that will fail from a new initial state?

%% file: tables/06-human.tex
\begin{panel}
\captionof{table}{Discrepancy detection after unanimous predictions of success.}\label{tab:bridge}
\setlength{\tabcolsep}{4pt}\renewcommand{\arraystretch}{1.15}
\begin{tabular*}{\linewidth}{@{\extracolsep{\fill}}lrrr@{}}
\toprule
Replay outcome & All trials & All rated 5 (round 1) & All flagged a discrepancy (round 2)\\
\midrule
Failure & 120 & \AllTop{} & \ThenAll/\AllTop{} (77.9\%)\\
Success & 80 & \TopControl{} & \ThenControl/\TopControl{} (1.5\%)\\
\bottomrule
\end{tabular*}
\par\smallskip{\footnotesize\raggedright The last column includes only trials that all three observers rated 5 (very likely to succeed) in round 1. All three observers had to identify a task-relevant discrepancy, but they could disagree on its category or frame.\par}
\end{panel}

%% file: sections/06-verification.tex
\section{Can Execution History Improve Failure Prediction?}\label{sec:verify}

\subsection{What information is available before replay?}

We study failure prediction within a task. Historical trials and candidate sequences share the task instruction and success criterion but have disjoint initial states. Among visually accepted candidates, we test whether labels from past simulator replays improve failure prediction before the candidate is replayed.

For each task, we collect action sequences and replay outcomes from 15 initial states (indices 0--14), retaining both successes and failures. Different checkpoints and sampling seeds can yield different actions from the same state. The resulting histories contain 45, 60, and 30 records per task in Object, Goal, and Spatial, respectively.

\term{Sample sizes.} In the main comparison, we fit a separate logistic regression for each task using all historical actions and replay labels for that task. For example, the bowl-placement model uses only the 60 bowl-placement records. The action and visual classifiers pool tasks within a suite. Nearest-neighbor voting and retrieval-augmented judges select up to 16 examples per candidate from the corresponding task history. Appendix~\ref{app:inputs} details the training sets, retrieval pools, and features.

This section compares methods on initial states 15--29, which we used during development. Section~\ref{sec:held} reports comparisons on states held out from rule selection.

\term{From prediction to filtering.} Simulator outcomes serve two distinct roles. Predictors may fit models or retrieve examples using historical outcomes. We withhold the candidate's outcome for evaluation. The first stage applies the visual reward model to the generated video. The second predicts replay success for accepted sequences. It can veto an acceptance but cannot recover an initial rejection. Neither stage updates the policy.

\term{Metrics.} Over all trajectories, balanced accuracy (BA) averages the fraction of actual successes retained and the fraction of actual failures rejected. Within the visually accepted set, we also count failures caught and successes lost to the second stage. To measure discrimination under a common instruction, we compute within-task AUC by pairing accepted successes and failures from the same task. Assigning high scores to every candidate in an easy task cannot by itself improve this metric.

\subsection{Which information in historical examples is useful?}

We first ask the vision-language model GPT-6.2 Astra (hereafter GPT) to predict replay success given sampled frames from the generated video, a gripper timeline, and a motion summary. We compare the candidate alone, the candidate with a fixed set of examples from the same task, and the candidate with examples retrieved by action similarity. Each example includes its replay outcome (Appendix~\ref{app:inputs}).

On the Object development set, BA increased from 82.6\% to 86.2\% to 88.4\% across these conditions (Table~\ref{tab:devbrief}). The ordering was the same on Goal. Providing fixed examples increased GPT's within-task AUC from 0.544 to 0.787 on Object and from 0.617 to 0.731 on Goal. The examples thus helped distinguish attempts at the same task.

\begin{panel}
\captionof{table}{Development results by use of execution history.}\label{tab:devbrief}
\footnotesize\setlength{\tabcolsep}{5pt}\renewcommand{\arraystretch}{1.11}
\begin{tabular}{@{}lrrrrrr@{}}
\toprule
&\multicolumn{3}{c}{Object (450 trials)}&\multicolumn{3}{c}{Goal (270 trials)}\\
\cmidrule(lr){2-4}\cmidrule(l){5-7}
Records per task &\multicolumn{3}{c}{45}&\multicolumn{3}{c}{60}\\
\midrule
Decision rule & BA (\%) & Caught & Lost & BA (\%) & Caught & Lost\\
\midrule
Visual reward alone &81.8&0&0&75.7&0&0\\
GPT, no examples &82.6&3&0&71.4&17&25\\
Logistic regression, full history &86.9&37&21&82.4&41&18\\
\midrule
Logistic regression, fixed examples &83.7&45&47&76.8&28&21\\
GPT, fixed examples &86.2&40&28&77.9&30&20\\
\midrule
Voting, retrieved neighbors &85.0&27&18&83.3&41&16\\
GPT, retrieved neighbors &88.4&35&11&81.0&39&20\\
\bottomrule
\end{tabular}
\par\smallskip{\footnotesize\raggedright Fixed-example conditions share up to 16 records per task. Retrieval conditions share the same neighbors per candidate. BA covers all trials. Caught and lost count failures and successes removed from the accepted set, which contained 71 failures and 248 successes in Object and 64 failures and 118 successes in Goal.\par}
\end{panel}

\term{Contribution of outcome labels.} On the Goal development set, we shuffled the replay labels while preserving the neighbors and their order. With reasoning enabled, Qwen3.5-27B achieved 54.70\% BA with shuffled labels and 69.10\% with the correct labels. This sensitivity motivates a simpler alternative that uses the labels directly.

\subsection{Does each candidate require a vision-language judge?}\label{sec:simple}

All methods use the same visual screen. Logistic regression then predicts success from action features, voting weights the neighbors' labels by action similarity, and GPT interprets historical examples in light of the candidate's generated observations and actions.

\term{Full task history.} With 45 records per task on Object, logistic regression achieved 86.9\% BA, compared with 88.4\% for GPT-6.2 Astra with retrieval. With 60 records per task on Goal, regression reached 82.4\% and GPT reached 81.0\%. In this comparison GPT saw at most 16 neighbors per candidate.

\term{Matched fixed examples.} We refit each regression on at most 16 fixed records per task and supplied those same records to GPT. BA was 83.7\% for regression and 86.2\% for GPT on Object, and 76.8\% and 77.9\%, respectively, on Goal. Both point estimates favored GPT, but both paired 95\% CIs included zero (Appendix~\ref{app:small}).

\term{Matched retrieved neighbors.} On Object, GPT caught eight more failures and lost seven fewer successes than voting. On Goal, voting caught two more failures and lost four fewer successes than GPT. The incremental benefit of querying GPT for each candidate thus varied by suite.

Neither development comparison establishes equivalence between regression and GPT. We next test whether the gains from regression and voting persist at held-out initial states of the same tasks.

%% file: sections/07-transfer.tex
\section{Do These Gains Generalize to Held-Out Scenes?}\label{sec:held}

\subsection{Which initial states were held out?}

For Goal, we retain the history from states 0--14 and exclude the stove task, which had no historical failures. The nine remaining tasks provide 540 records, 60 per regression model. We hold out states 40--49, pairing each with two checkpoints and two seeds for a total of 90 scenes and 360 trials. In Spatial, states 0--14 provide 300 records across ten tasks, 30 per model. States 30--49 yield 400 held-out trials. We held out these states specifically for the filter comparisons. The aggregate analysis in Section~\ref{sec:risk} includes these trials, and some failure cases were already known.

In each suite we compare task-specific logistic regression on actions, an action classifier, a visual classifier, and within-task nearest-neighbor voting. The first three fit historical replay labels, whereas voting weights the labels of retrieved neighbors directly. Acceptance requires both visual acceptance and a second-stage score above 0.5. For each of the four comparisons per suite, we test trial-level correctness using McNemar's test and differences in BA using a scene-level sign-flip test. We apply Holm correction separately to each family of four tests and require both adjusted $p$-values to fall below 0.05.

A supplementary Goal evaluation used two prespecified prompts and a fixed retry protocol for Qwen3.5 with reasoning enabled. We locked all 259 predictions under each condition before revealing the held-out labels for a single evaluation. We separately adjusted the three comparisons of retrieval against no examples, visual screening alone, and voting. GPT was evaluated only during development.

\subsection{Do previous outcomes help predict new attempts in Goal?}

Of 360 sequences, 191 succeeded on replay and 169 failed. The visual model accepted 259, including 173 successes and 86 failures. Table~\ref{tab:goal} reports BA over all trials and the cost of filtering the accepted subset. Every method in the table rejects the 101 sequences excluded by the visual screen.

\begin{panel}
\captionof{table}{One-time evaluation on the Goal holdout.}\label{tab:goal}
\footnotesize\setlength{\tabcolsep}{5pt}\renewcommand{\arraystretch}{1.15}
\begin{tabular}{@{}lrrrrr@{}}
\toprule
& All 360 & \multicolumn{4}{c}{259 visually accepted sequences}\\
\cmidrule(lr){2-2}\cmidrule(l){3-6}
Second stage & BA (\%) & Caught/86 & Lost/173 & Successes/kept & AUC\\
\midrule
None &69.84&0&0&173/259&0.500\\
Task-specific logistic regression &\textnormal{79.18}&59&31&142/169&0.760\\
Action classifier &76.66&54&35&138/170&0.714\\
Visual classifier &76.35&45&26&147/188&0.646\\
Within-task voting &\textnormal{78.98}&53&25&148/181&0.755\\
\midrule
Qwen3.5, no examples &49.70&85&173&0/1&0.521\\
Qwen3.5, retrieval &66.44&69&91&82/99&0.680\\
\bottomrule
\end{tabular}
\par\smallskip{\footnotesize\raggedright Caught and lost count rejections among the 86 failures and 173 successes, respectively. AUC uses within-task pairs from the accepted set. Regression and voting passed both adjusted tests against the visual screen. Both Qwen3.5 conditions used reasoning.\par}
\end{panel}

Logistic regression and voting improved BA from 69.84\% to 79.18\% and 78.98\%, respectively. Both improvements met the prespecified significance criteria after correction. Voting minus regression yielded a difference of $-0.2$ pp (unadjusted 95\% CI $[-2.7,2.4]$). The other two classifiers also had higher point estimates than the visual screen, but neither passed both adjusted tests.

The two leading methods retained different candidates. Voting caught 53 of the 86 failures, leaving 33, and reduced the number of retained successes from 173 to 148. Regression removed six more failures than voting at the cost of six additional successes.

\term{Can a change in visual threshold yield comparable gains?} After revealing the labels, we applied each of the 18 visual rules in Appendix~\ref{app:threshold} to all 360 sequences. The highest observed BA was 71.17\%, below both regression (79.18\%) and voting (78.98\%). Requiring scores above 0.90 for 20 consecutive frames retained 217 sequences, comprising 148 successes and 69 failures. Voting retained 181 sequences, with the same number of successes but only 33 failures. This post hoc comparison falls outside the prespecified tests in Table~\ref{tab:goal}.

\subsection{Does a judge that benefits from retrieval outperform voting?}

Without examples, Qwen3.5 accepted just one sequence, which failed on replay. Retrieval increased BA from 49.70\% to 66.44\% and within-task AUC from 0.521 to 0.680. BA remained 3.41 pp below the visual screen, with a CI spanning zero. It was 12.54 pp lower than voting on the same history, a significant difference (Appendix~\ref{app:qwen}).

Voting retained 148 successes and the retrieval-augmented judge retained 82. Yet the success rates among retained sequences differed by only about one percentage point (81.8\% vs.\ 82.8\%). The judge caught 16 more failures but lost 66 more successes. Seventeen outputs remained truncated after retries, triggering rejection under the prespecified rule. These included 14 successes and three failures. Output completion therefore contributed to the difference.

\subsection{Do the results extend to other tasks or world models?}

\term{New states of familiar tasks.} On the 400 held-out Spatial trials, voting increased BA from 71.02\% to 76.03\%, catching 44 of 82 failures and losing 34 of 200 successes. None of the four methods passed both adjusted tests (Appendix~\ref{app:extra}). Among accepted trials, voting achieved an AUC of 0.712 when pooling tasks but only 0.555 within tasks. Identifying harder tasks need not help distinguish more reliable actions for a given instruction.

\term{Source of historical labels.} On a separate Goal sample used for development diagnostics, we held candidates and the pooled action model specification fixed and varied the training data. BA was 64.2\% with Object labels and 79.7\% with Goal labels (Appendix~\ref{app:pilot}). This result shows sensitivity to the training distribution for the pooled model. It leaves open whether within-task voting transfers to novel tasks.

\term{World model.} On OpenSora, neither suite showed significant second-stage gains after correction. Although replay failures occurred under both world models, the ability of a given filter to detect them requires separate evaluation.

\subsection{Can replay predictions guide policy selection and training?}

\term{Policy selection.} For each of nine Goal tasks, we selected one of two checkpoints and measured regret in terms of direct policy success. Selecting by visual acceptance fell 2.2 pp short of the better checkpoint on average. Even with access to every replay outcome, selecting by replay success incurred 10.2 pp of average regret. Executing fixed actions and responding to feedback measure distinct capabilities.

\term{Policy training.} On Object, we trained behavior cloning policies on sequences filtered by GPT with retrieval and on equally sized stratified random samples. Across three paired runs, filtering yielded 29 additional successes, with seed 121 alone contributing 30. The pooled interval lies above zero but captures only variation across evaluation scenes conditional on the trained policies. These results cannot establish a reproducible training benefit or predict whether voting would improve training on Goal (Appendix~\ref{app:policy}).

%% file: sections/08-discussion.tex
\section{Discussion and Limitations}

\term{Reusing actions and deploying policies.} Consider the bowl-placement task in the introduction. For a library of reusable actions, the relevant success fraction is 83/141. For deployment of a policy that can respond to feedback, it is 140/200. The first measures the reliability of selected actions. The second measures the policy's performance as observations change. Each decision requires its own validation.

\term{Interpreting the 27.0\% failure rate.} This estimate measures how often an accepted sequence fails under our replay protocol. Its confidence interval reflects variation across scenes within the three suites. We verified actions and initial states and repeated a small number of replays (Appendix~\ref{app:reset}). The saved states omit some internal simulator variables. Without systematic repetition, we cannot estimate how often the outcome of the same sequence changes across executions or attribute all 865 failures to the world model.

\term{Visual reward and action reliability.} A higher threshold or a requirement for consecutive positive frames can exclude trials with only brief visual evidence of success. Evidence of success can also persist in the generated video even when the same actions fail in simulation. Stricter rules change the composition of the accepted set. Weighting suites by their original shares of accepted sequences yields a failure rate of 26.81\% under the strictest rule, close to the original 26.97\% (Appendix~\ref{app:threshold}). Evaluations should report how many successes and failures a rule retains and which tasks contribute them.

\term{Limits of visual evidence.} Changing the world model while holding failed actions fixed reversed 97 acceptance decisions. The reward model also rejected most of the false acceptances we examined when shown the replay. Generation errors, occlusion, and reward model biases may all contribute. Conversely, a brief success can satisfy the simulator's any-step criterion yet fall short of the required number of positive frames.

The paired human judgments identify visible differences, such as whether an object rises with the gripper. Observers could submit early in round 1 and often disagreed on the first discernible frame in round 2. Visual judgments alone cannot recover contact forces or identify the instant at which physical trajectories began to diverge.

\term{What execution history adds.} Repeated tasks provide evidence beyond the generated video. In Goal, logistic regression trained on 60 records per task improved prediction at new initial states. At inference time the regression uses only candidate action features, avoiding a separate vision-language query for each sequence. Video generation and visual screening still incur costs. The weaker within-task discrimination on Spatial motivates further study of how closely historical actions and scene conditions must match new candidates.

When every candidate can be replayed, direct verification gives the outcome of each execution. If historical records already exist and the replay budget is limited, predictions may help prioritize candidates. In a post hoc analysis on Goal, 148 of the 181 sequences selected by voting succeeded. Random sampling from the visually accepted set with the same per-task quotas would yield 137.08 successes in expectation. We derived the quotas from voting after selection. Building the history also requires executions, and this comparison measures neither wall-clock time nor compute savings.

\term{Implications for task adaptation.} The 30--60 records per task include repeated trials from the same initial states. Regression performance declined when training on at most 16 fixed examples (Table~\ref{tab:devbrief}, Appendix~\ref{app:small}). The number of physical executions required to achieve comparable performance remains unknown. We did not update the policy online, so improved prediction at new states does not establish faster policy learning.

Selecting among multiple candidate actions for a single observation requires finer discrimination. PlanDiv generates candidate action chunks for different latent plans and ranks them by their likelihood under the policy~\cite{plandiv}. Our within-task AUC permits comparisons across initial states. Whether execution history improves ranking from a common initial state remains open.

\term{Scope.} All executions took place in LIBERO simulation. The human study used quota sampling and three independent observers. We examined the development data repeatedly, and the held-out evaluations cover new states of familiar tasks. Policy selection involved only two checkpoints per task. Generalization to unseen tasks and physical robots remains untested.

\section{Conclusion}

In WoVR, 27.0\% of visually accepted sequences failed in simulation. From the same initial states as these failures, the policy succeeded in 71.3\% of trials when acting on simulator feedback. Human observers often identified discrepancies once they saw the replay but struggled to anticipate failures from generated video alone. Prior outcomes helped detect some failures at new initial states, with gains that varied by suite and came at the cost of rejecting successful sequences. Reusing an action sequence calls for verifying those actions from the intended initial state. Deploying a policy calls for evaluating its decisions under continued feedback.

%% file: sections/appendices.tex
\section{Experimental Details}

\subsection{Rollout generation and pairing}\label{app:reset}

We used the suite-specific Wan checkpoints released by RLinf for WoVR and RLinf's OpenSora checkpoints for the second set of comparisons. We retain the experiment identifiers \texttt{traj1} and \texttt{trajall} for the policy variants, with an additional \texttt{grpo} variant for Object. The policy observes a single $256\times256$ third-person image. After 15 settling steps, it samples eight-step chunks of seven-dimensional commands at temperature 1.6. The horizons are 240 steps for Object and Spatial and 304 steps for Goal. We apply the corresponding LIBERO \texttt{no\_noops} action scaling statistics for each suite and store the denormalized commands sent to the environment.

\input{figures/01-pair}

We match task, initial state index, policy checkpoint, and sampling seed. The policy sampler also uses the chunk index to align random draws across feedback conditions. We use \texttt{rlinf-libero} 0.1.3, robosuite 1.4.1, and MuJoCo 3.3.7. Before each replay, we set the environment seed to 0, reset the environment, restore the designated initial state, and execute the same 15 no-op steps with the gripper open that preceded the initial image for generation.

\term{Fixture poses.} Restoring generalized positions and velocities (\texttt{qpos} and \texttt{qvel}) can leave some fixtures at poses written into the simulator model during reset. In Spatial task 4, the cabinet and stove could therefore differ in pose even when robot joint positions matched. We created a fresh environment for each trial and replaced all 100 early trials of this task and their corresponding reference runs. The cabinet and stove matched their recorded initial positions and orientations in all 100 final replays.

\term{Checks across all 4,500 WoVR trials.} We first compared each of 3,000 Spatial files covering generation, replay, and direct execution with its reference initial frame. Pixelwise comparisons found differences in 573 files, each affecting at most four pixels by one intensity level. After inspection, we set tolerances of at most ten differing pixels and one intensity level per channel, and required initial positions to differ by less than $10^{-6}$. All Spatial files passed.

We then paired generation and replay records across all three suites. Action arrays matched elementwise in all 4,500 pairs. Initial \texttt{qpos} and \texttt{qvel} matched the reference at the precision stored in the replay files. Of 4,500 initial frame pairs, 421 differed at the pixel level (0 Object, 143 Goal, 278 Spatial), all within the stated tolerance. This comparison counts one pair per trial. The preceding Spatial check counts files.

\term{Spot checks of full sequences.} We selected a targeted sample of five sequences (three failures and two successes) and re-executed them from saved initial states with camera rendering disabled. Across seven additional executions (two in Object, two in Goal, and three in Spatial), positions, velocities, and success flags matched the originals at every step at the stored precision. Five distinct trajectories are insufficient to estimate the frequency of outcome reversals in the full sample.

\subsection{Historical data and model inputs}\label{app:inputs}

\begin{panel}
\captionof{table}{Execution histories, retrieval pools, and training sample sizes.}\label{tab:history}
\footnotesize\setlength{\tabcolsep}{7pt}\renewcommand{\arraystretch}{1.16}
\begin{tabular}{@{}lrrr@{}}
\toprule
Quantity & Object & Goal & Spatial\\
\midrule
Tasks & 10 & 9 & 10\\
States per task $\times$ checkpoints $\times$ seeds & $15\times3\times1$ & $15\times2\times2$ & $15\times2\times1$\\
Training records per task-specific regression & 45 & 60 & 30\\
Records available for retrieval per task & 45 & 60 & 30\\
Maximum neighbors per vote & 16 & 16 & 16\\
Training records per pooled classifier & 450 & 540 & 300\\
\bottomrule
\end{tabular}
\par\smallskip{\footnotesize\raggedright All histories use initial states 0--14. GPT with retrieval and voting use identical neighbors on Object and Goal. We did not evaluate GPT on Spatial. Training counts refer only to labeled trajectories used by second-stage classifiers.\par}
\end{panel}

\term{Splits.} In Goal, we excluded the stove task because its history contained no failures. We used two seeds for the history and only seed 0 for development. The Object, Goal, and Spatial development sets contain 450, 270, and 300 trials, with 250, 124, and 162 replay successes, respectively. All use states 15--29, disjoint from the histories.

\term{Task-specific logistic regression.} Each trajectory contributes one action feature vector labeled by any-step replay success. Training includes visually accepted and rejected sequences. Within each 20-step block, we clip each of the six motion channels to $[-1,1]$ and sum each channel separately. We also count steps with a positive gripper command. We concatenate the blocks in order and standardize each feature within the task history. Object and Spatial use the first 240 steps. Goal regression uses 304 steps for development and 240 for the holdout. Differences between the two scores therefore do not isolate generalization loss.

We assign states to five folds by initial state index modulo 5, grouping all trials from a state. We select the $L_2$ regularization parameter from $\{1,10,100,1000\}$ by out-of-fold log loss and refit on the full task history. At inference, the model receives only the candidate's action features. The separate action and visual classifiers pool tasks within each suite (Table~\ref{tab:history}).

\term{Judge inputs and neighbor selection.} Development comparisons also include Qwen3-VL-32B~\cite{qwen} alongside GPT and Qwen3.5. The recorded GPT endpoint was \texttt{gpt-6.2-astra}. Candidate inputs comprise nine generated frames, a gripper timeline, and a motion summary. Each historical example includes its initial frame, action summary, and replay outcome. Retrieval uses the first 240 action steps and selects up to eight successes and eight failures.

For feature $j$, we divide the difference between candidate and example by $\sigma_j+0.1$, where $\sigma_j$ is the standard deviation in the task history. We rank examples by the mean squared standardized difference across features and select the nearest examples separately within each outcome class. We leave shortages unfilled. For a neighbor at root mean squared distance $d$, we assign a voting weight of $1/(d+0.05)$. The vote accepts if the weighted success fraction exceeds one half.

The visual classifier fits regularized logistic regression to reduced-dimensional features and task identity. For Object and Goal, five-fold cross-validation within the history selected reward model features by log loss. Goal uses 16 uniformly spaced frames. Object adds eight frames around gripper closure, so frame selection incorporates action timing. Spatial uses reward model features. With only 16 uniformly spaced frames, within-task AUC among accepted Object sequences is 0.698 with reward model features and 0.688 with Qwen features.

\subsection{Human study sampling and presentation order}

The failure/success quotas were 36/24 for WoVR Object, 48/32 for Goal, 12/8 for Spatial, and 12/8 each for OpenSora Object and Spatial. All initial state indices were below 30. No instruction and initial state pair appeared twice. The instructions defined success as satisfying all conditions at any one step. A, B, and C each independently submitted round 1 before starting round 2. The researcher completed only round 1. All seven submissions matched the assigned 200 items and presentation order. No video problems were reported. We used the original judgments without adjudication and excluded the researcher from majority votes.

\par

\section{Trajectory Retention and Statistical Inference}

\subsection{Units of analysis and scene bootstrap}\label{app:stat}

\term{Primary WoVR analysis.} We sort scenes by task and initial state index within each suite. For each replicate, we independently sample 500 scenes with replacement from each suite's 500 scenes. We keep all checkpoint and seed combinations together, contributing 3, 4, and 2 trials per sampled scene in Object, Goal, and Spatial, respectively. We divide the pooled count of false acceptances by the pooled number of accepted sequences. Using NumPy's \texttt{default\_rng(1234)}, we generate 10,000 replicates per suite in the order Object, Goal, Spatial. The 2.5th and 97.5th percentiles give pointwise 95\% intervals. Suite-specific risks and gaps use the same draws.

\begin{panel}
\captionof{table}{False acceptances among replay failures, false rejections ($B$), conditional risk, and the aggregate gap in WoVR.}\label{tab:gaps}
\footnotesize\setlength{\tabcolsep}{5pt}\renewcommand{\arraystretch}{1.15}
\begin{tabular}{@{}lrrrr@{}}
\toprule
Suite & $F$/all failures & $B$ & Failure given acceptance (\%) & Gap (pp)\\
\midrule
Object &236/648 (36.4\%)&3&21.75 [19.28, 24.20]&15.53 [13.60, 17.40]\\
Goal &425/891 (47.7\%)&112&29.89 [26.92, 33.12]&15.65 [13.00, 18.30]\\
Spatial &204/447 (45.6\%)&57&29.14 [25.57, 32.75]&14.70 [11.50, 17.90]\\
\midrule
Total &865/1,986 (43.6\%)&172&26.97 [25.21, 28.79]&15.40 [13.91, 16.96]\\
\bottomrule
\end{tabular}
\end{panel}

\term{OpenSora comparisons.} Among 648 Object replay failures, both videos were accepted in 163 cases, only WoVR in 73, only OpenSora in 24, and neither in 388. In OpenSora Spatial, acceptance exceeded replay success on all 10 tasks. Excluding task 4 still left 195 failures among 741 accepted sequences (26.3\%).

For the world model comparisons, we sample 500 scenes with replacement from each suite's 500 task and initial state pairs, keeping checkpoints and seeds together. After sorting by task and initial state, we use NumPy's default generator with seed 1234 to draw 5,000 replicates for Object followed by 5,000 for Spatial. The 2.5th and 97.5th percentiles of acceptance minus replay success give the interval endpoints. These intervals capture variation under the observed scene composition and do not quantify uncertainty about new generators.

\term{Verifier comparisons.} We use 2,000 paired scene bootstrap replicates. The exact McNemar test compares the two counts of trials in which only one method is correct. The sign-flip test jointly reverses the sign of each scene's contribution to the BA difference. We apply Holm correction separately to each test family. The 11 Object comparisons were selected after inspecting early results. For Goal retrieval we specified two primary comparisons before scoring the prompt, reusing the development set. Intervals are pointwise and differences use unrounded scores.

\subsection{How many sequences does each method retain?}
\input{tables/04-retention}

On Goal, GPT with retrieval retained 123 sequences, of which 98 succeeded. The success fraction rose from 118/182 (64.8\%) to 98/123 (79.7\%). Voting on the same examples retained 125 sequences, including 102 successes (81.6\%). On Spatial, voting retained 118 successes among 149 sequences, compared with 145 among 210 before filtering.

\par

\input{sections/threshold}

\section{Development Comparisons and Prompt Controls}\label{app:dev}
\subsection{Two-stage filtering}
\input{tables/03-accuracy}

\term{GPT with retrieval versus task-specific regression.} BA differences (GPT minus regression) were $+1.5$ pp on Object (95\% CI $[-1.5,4.5]$) and $-1.5$ pp on Goal ($[-5.8,2.5]$). The latter comparison was supplementary. Differences use unrounded scores and paired scene bootstrap intervals.

\term{Comparisons with visual screening and voting.} On Object, adding GPT with retrieval improved BA by 6.6 pp over the visual reward model alone (95\% CI $[3.8,9.5]$). Holm-adjusted $p$-values were 0.0059 for the exact McNemar test and 0.00055 for the scene-level sign-flip test.

On Goal, the improvement over visual screening was 5.3 pp ($[0.6,9.8]$), with adjusted $p$-values of 0.037 and 0.093, respectively. The tests differ both in their statistics and in how they account for repeated trials within scenes. Compared with voting, the difference was $-2.3$ pp ($[-6.5,1.6]$). Evidence for improvement on Goal therefore depends on the comparator and test.

On Object, GPT with retrieval rejected only 11 successes. To assess how much of this trade-off arose from the examples themselves, we supplied Qwen3.5-27B with the same prompt and neighbors, enabling or disabling reasoning. We evaluated this model separately from Qwen3-VL-32B in Table~\ref{tab:ba}. All scores include the initial visual screen.

\begin{panel}
\captionof{table}{Changing the judge on the Object development set.}\label{tab:objq}
\par\smallskip{\footnotesize\raggedright BA uses all 450 trials. AUC uses continuous judge scores within the visually accepted set.\par}
\setlength{\tabcolsep}{5pt}
\begin{tabular}{@{}llrrrr@{}}
\toprule
Judge & Examples & BA (\%) & Caught/71 & Lost/248 & AUC\\
\midrule
GPT & None &82.6&3&0&0.587\\
GPT & Neighbors &88.4&35&11&0.724\\
\midrule
Qwen3.5 (reasoning off) & None &55.4&50&195&0.444\\
Qwen3.5 (reasoning off) & Neighbors &78.0&4&24&0.480\\
Qwen3.5 (reasoning on) & None &51.1&70&241&0.516\\
Qwen3.5 (reasoning on) & Neighbors &81.8&35&44&0.658\\
\bottomrule
\end{tabular}
\end{panel}

\term{Equal numbers of failures detected, four times as many successes lost.}
With reasoning enabled, retrieval shifted Qwen3.5 from rejecting nearly every candidate to retaining 204 successes. It caught the same 35 failures as GPT with retrieval but rejected 44 successes. Its BA matched the visual screen and fell 6.6 pp below GPT with retrieval (CI for the difference $[-9.4,-4.0]$). Without reasoning, examples also sharply reduced false rejections, but the judge caught only four failures. A shift in acceptance propensity can improve scores without a corresponding gain in discrimination.

\subsection{Fixed-example sampling and paired tests}\label{app:small}

\term{Sampling.} For Table~\ref{tab:devbrief}, we selected up to eight successes and eight failures per task from the labeled history. Object used 11 or 16 records per task (155 total). Goal used 14--16 (141 total). All candidates for a task shared these records. Both methods used identical historical trials and labels but differed in representation and prediction. Sampling by outcome changes both sample size and class composition. These subsets do not represent the first 16 trials in chronological order and cannot establish the minimum number of executions required.

\term{Paired differences.} BA differences (GPT minus regression) were $+2.6$ pp on Object (95\% CI $[-0.5,5.7]$) and $+1.1$ pp on Goal ($[-3.9,6.3]$). We used unrounded scores and 2,000 paired scene bootstrap replicates for pointwise intervals. Holm-adjusted McNemar and scene sign-flip $p$-values were 0.83 and 0.86 on Object and 1.00 for both on Goal.

\subsection{Standalone judgments without visual screening}

To test whether a short summary of prior experience could replace the original examples, each judge independently assessed the entire development set without a visual veto. This change from Table~\ref{tab:ba} separates the effect of the prompt from the protection provided by the first stage.

\input{tables/05-controls}

On Object, Qwen3-VL scored lower with rules inferred from the original labels than with rules inferred from shuffled labels. The ordering reversed on Goal. The results provide little evidence that these summaries preserve useful distinctions in the labels. GPT also lost accuracy on Object when using its own inferred rules.

\section{Filtering on Spatial and OpenSora}\label{app:extra}
\subsection{Development and held-out results on WoVR Spatial}
Voting improved development BA by 4.0 pp on WoVR Spatial ($[-1.0,8.9]$). Logistic regression achieved 0.670 AUC across all accepted trials but only 0.549 within tasks. A classifier can distinguish the risks associated with different instructions yet struggle to select the better of two action sequences for the same instruction.

We fit only on initial states 0--14. Five-fold selection within the training set chose reward model features from 16 evenly spaced frames. The holdout contains 200 scenes and 400 trials with 225 replay successes. The accepted set contains 200 successes and 82 failures. We used 2,000 paired scene bootstrap replicates and 20,000 scene sign flips, requiring both adjusted $p$-values below 0.05. In table order, AUCs among accepted trials were 0.688, 0.670, 0.710, and 0.712. Within tasks, they were 0.523, 0.504, 0.588, and 0.555.

\begin{panel}
\captionof{table}{Paired comparisons on the Spatial holdout.}\label{tab:extra}
\par\smallskip{\footnotesize\raggedright Baseline BA was 71.02\%. Intervals are pointwise. We apply Holm correction across the four comparisons separately for each test.\par}
\footnotesize\setlength{\tabcolsep}{5pt}\renewcommand{\arraystretch}{1.18}
\begin{tabular}{@{}lrrrrr@{}}
\toprule
Second stage & BA (\%) & Change in pp [95\% CI] & Caught/lost & $p_{\rm McN}$ & $p_{\rm flip}$\\
\midrule
Task-specific regression & 73.46 & $+2.44\ [-1.84,6.64]$ & 42/43 & 1.000 & 0.675 \\
Action classifier & 72.13 & $+1.11\ [-3.04,5.01]$ & 42/49 & 1.000 & 0.675 \\
Visual classifier & 76.16 & $+5.14\ [1.48,8.96]$ & 39/27 & 0.701 & 0.076 \\
Neighbor voting & 76.03 & $+5.02\ [1.21,8.82]$ & 44/34 & 0.925 & 0.087 \\
\bottomrule
\end{tabular}
\end{panel}

\par
\subsection{Second-stage filtering on OpenSora}
Voting increased BA by 1.4 pp on Object and 5.6 pp on Spatial. None of the five comparisons per suite showed a significant gain after Holm correction. We have not evaluated vision-language judges in either setting. The discrepancy between visual acceptance and replay recurs across settings, whereas evidence for the efficacy of any particular filter is more limited.
\section{Exploratory AI Video Analysis}\label{app:ai}

We inspected all 236 Object and 425 Goal false acceptances in WoVR. Seven AI annotators divided the trials, with one judgment per pair. Annotators saw eight sampled time points aligned by action step, including enlarged interaction regions, and marked the earliest discernible discrepancy. These labels describe visible behavior. A missed grasp between sampled frames, for instance, may become apparent only after the arm moves away.

\input{figures/03-mechanisms}

The labels describe only what was visible at the eight sampled times. Human observers could inspect each frame and report no discrepancy or insufficient evidence. Among 84 failures common to both analyses, AI assigned 65 to the first three categories. Observers A, B, and C assigned 70, 54, and 64, respectively. Their exact category matched the AI label in 62, 46, and 55 cases. The resulting proportions depend on the viewing protocol.

A separate blinded AI evaluation mixed 196 false acceptances with 112 replay successes and showed only generated observations. Ranking by confidence, with positive signs for predicted failures and negative signs for predicted successes, yielded an AUC of 0.51. The sample composition, presentation protocol, and scoring rule limit interpretation.

\par
\input{sections/human-detail}
\par
\input{sections/followup}
\par

%% file: figures/01-pair.tex
\begin{panel}
\setlength{\tabcolsep}{0pt}
\begin{tabular}{@{}c@{\hspace{.02\linewidth}}c@{}}
 & \makebox[.85\linewidth]{\makebox[.2125\linewidth]{Initial}\makebox[.2125\linewidth]{Step 50}\makebox[.2125\linewidth]{Step 90}\makebox[.2125\linewidth]{Step 240}}\\[2pt]
\textcolor{teal}{\shortstack{Generated\\$A=1$}} &
\raisebox{-.43\height}{\includegraphics[width=.85\linewidth]{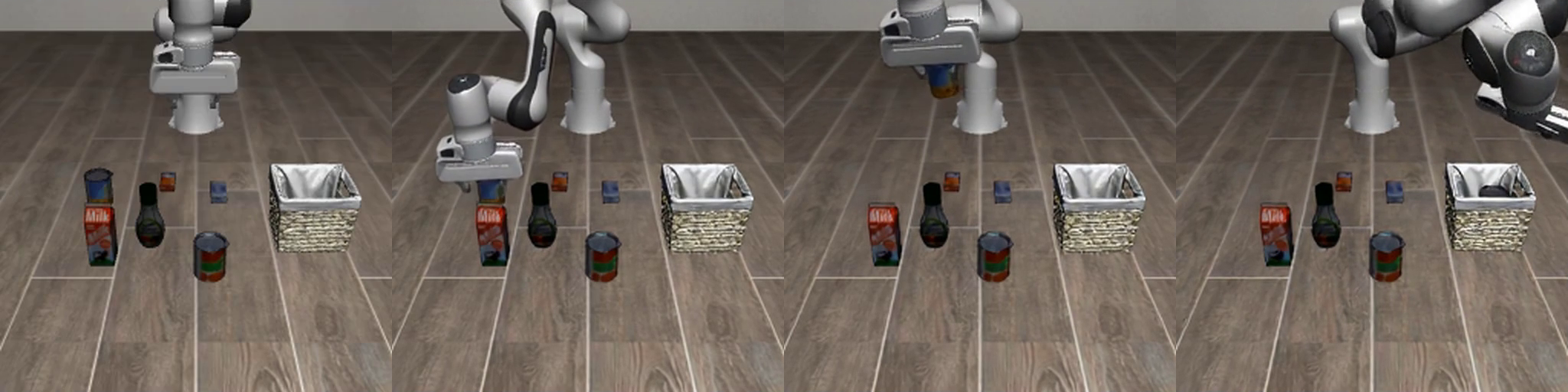}}\\[4pt]
\textcolor{rust}{\shortstack{Replay\\$R=0$}} &
\raisebox{-.43\height}{\includegraphics[width=.85\linewidth]{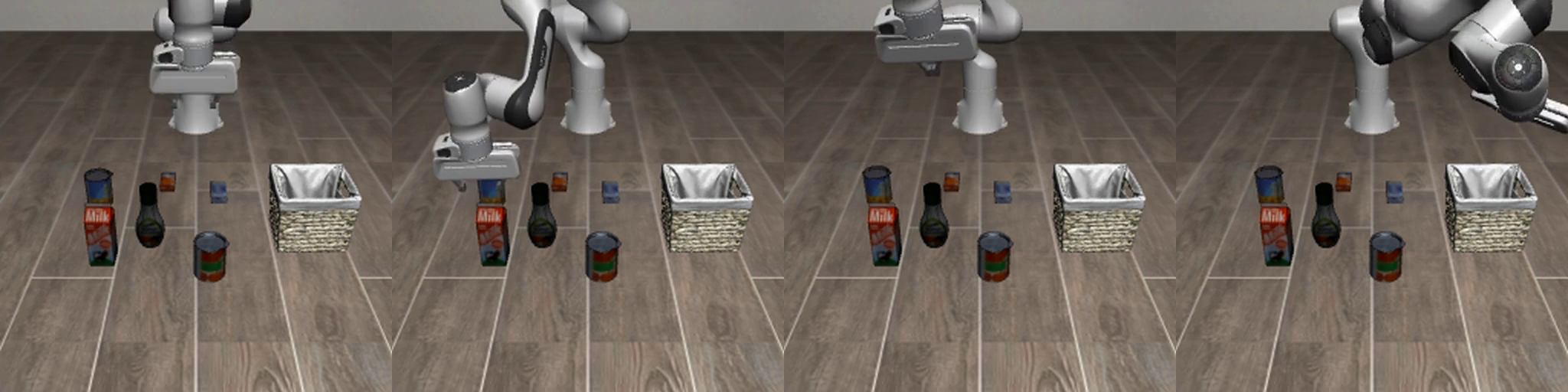}}
\end{tabular}
\captionof{figure}{An accepted sequence that failed on replay (Object trial \texttt{grpo\_t0\_i0\_s0}). Both rows use identical commands and are aligned by action step. In the generated video, the gripper moves the soup carton toward the basket. On replay, the carton remains on the left. The reward model classified 95 frames as successful in the generated video. The matched direct policy run succeeded.}\label{fig:pair}
\end{panel}

%% file: tables/04-retention.tex
\begin{panel}
\captionof{table}{Filtering among visually accepted sequences. “Caught” counts failures rejected, and “Lost” counts successes rejected. The success rate is the number of retained successes divided by the total retained. Retention is the fraction of initially accepted successes that survive filtering.}\label{tab:ret}
\par
\footnotesize
\setlength{\tabcolsep}{5pt}
\renewcommand{\arraystretch}{1.03}
\begin{tabular}{@{}llrrrrr@{}}
\toprule
Suite & Decision rule & Caught & Lost & Successes/kept & Success rate & Retention \\
\midrule
Object & Reward model alone & 0 & 0 & 248/319 & 77.7\% & 100.0\% \\
 & Qwen3-VL, no examples & 0 & 8 & 240/311 & 77.2\% & 96.8\% \\
 & Qwen3-VL, fixed examples & 0 & 1 & 247/318 & 77.7\% & 99.6\% \\
 & GPT, no examples & 3 & 0 & 248/316 & 78.5\% & 100.0\% \\
 & GPT, fixed examples & 40 & 28 & 220/251 & 87.6\% & 88.7\% \\
 & GPT, retrieval & 35 & 11 & 237/273 & 86.8\% & 95.6\% \\
 & Voting & 27 & 18 & 230/274 & 83.9\% & 92.7\% \\
 & Logistic regression on actions & 37 & 21 & 227/261 & 87.0\% & 91.5\% \\
 & Visual classifier & 30 & 16 & 232/273 & 85.0\% & 93.5\% \\
\midrule
Goal & Reward model alone & 0 & 0 & 118/182 & 64.8\% & 100.0\% \\
 & Qwen3-VL, no examples & 14 & 15 & 103/153 & 67.3\% & 87.3\% \\
 & Qwen3-VL, fixed examples & 0 & 1 & 117/181 & 64.6\% & 99.2\% \\
 & GPT, no examples & 17 & 25 & 93/140 & 66.4\% & 78.8\% \\
 & GPT, fixed examples & 30 & 20 & 98/132 & 74.2\% & 83.1\% \\
 & GPT, retrieval & 39 & 20 & 98/123 & 79.7\% & 83.1\% \\
 & Voting & 41 & 16 & 102/125 & 81.6\% & 86.4\% \\
 & Logistic regression on actions & 41 & 18 & 100/123 & 81.3\% & 84.7\% \\
 & Visual classifier & 27 & 13 & 105/142 & 73.9\% & 89.0\% \\
\midrule
Spatial & Reward model alone & 0 & 0 & 145/210 & 69.0\% & 100.0\% \\
 & Voting & 34 & 27 & 118/149 & 79.2\% & 81.4\% \\
 & Logistic regression on actions & 29 & 37 & 108/144 & 75.0\% & 74.5\% \\
 & Visual classifier & 22 & 18 & 127/170 & 74.7\% & 87.6\% \\
\bottomrule
\end{tabular}
\end{panel}

%% file: sections/threshold.tex
\subsection{Sensitivity to reward thresholds and positive frame counts}\label{app:threshold}

\term{Acceptance rules.} The reward model in Section~3.1 returns binary predictions. Applying a threshold of 0.80, 0.90, or 0.95 to these predictions yields identical decisions on every frame. To vary the score threshold itself, we use the sigmoid output $p$ before rounding and count a frame as positive if $p>0.80$, $p>0.90$, or $p>0.95$. For each threshold we require at least 5, 10, or 20 positive frames. We apply this requirement either to the total count across the video or to the longest consecutive run. These choices yield 18 rules. Applying the same six temporal criteria to the binary predictions provides six controls (Table~\ref{tab:grid}).

\begin{panel}
\captionof{table}{Sensitivity of visual acceptance to the scoring rule across all 4,500 WoVR trials.}\label{tab:grid}
\footnotesize\setlength{\tabcolsep}{3.4pt}\renewcommand{\arraystretch}{1.07}
\begin{tabular*}{\linewidth}{@{\extracolsep{\fill}}llrrrrrrr@{}}
\toprule
Cutoff & Frames & Kept & Success & Failure & Risk [95\% CI] & Recall & Gap & BA\\
\midrule
Binary & Any 5 & 3,249 & 2,365 & 884 & 27.21 [25.47, 29.02] & 94.07 & 16.33 & 74.78\\
\textnormal{Binary} & \textnormal{Any 10} & \textnormal{3,207} & \textnormal{2,342} & \textnormal{865} & \textnormal{26.97 [25.21, 28.79]} & \textnormal{93.16} & \textnormal{15.40} & \textnormal{74.80}\\
Binary & Any 20 & 3,152 & 2,303 & 849 & 26.94 [25.17, 28.75] & 91.61 & 14.18 & 74.43\\
Binary & Run 5 & 3,230 & 2,353 & 877 & 27.15 [25.41, 28.96] & 93.60 & 15.91 & 74.72\\
Binary & Run 10 & 3,172 & 2,321 & 851 & 26.83 [25.07, 28.64] & 92.32 & 14.62 & 74.74\\
Binary & Run 20 & 3,075 & 2,256 & 819 & 26.63 [24.86, 28.46] & 89.74 & 12.47 & 74.25\\
\midrule
0.80 & Any 5 & 3,177 & 2,324 & 853 & 26.85 [25.10, 28.67] & 92.44 & 14.73 & 74.75\\
0.80 & Any 10 & 3,127 & 2,290 & 837 & 26.77 [25.01, 28.58] & 91.09 & 13.62 & 74.47\\
0.80 & Any 20 & 3,019 & 2,213 & 806 & 26.70 [24.92, 28.52] & 88.03 & 11.22 & 73.72\\
0.80 & Run 5 & 3,156 & 2,312 & 844 & 26.74 [24.99, 28.55] & 91.96 & 14.27 & 74.73\\
0.80 & Run 10 & 3,072 & 2,257 & 815 & 26.53 [24.77, 28.34] & 89.78 & 12.40 & 74.37\\
0.80 & Run 20 & 2,911 & 2,145 & 766 & 26.31 [24.50, 28.16] & 85.32 & 8.82 & 73.38\\
\midrule
0.90 & Any 5 & 3,085 & 2,262 & 823 & 26.68 [24.91, 28.51] & 89.98 & 12.69 & 74.27\\
0.90 & Any 10 & 2,997 & 2,203 & 794 & 26.49 [24.70, 28.32] & 87.63 & 10.73 & 73.82\\
0.90 & Any 20 & 2,892 & 2,133 & 759 & 26.24 [24.43, 28.11] & 84.84 & 8.40 & 73.31\\
0.90 & Run 5 & 3,049 & 2,238 & 811 & 26.60 [24.81, 28.45] & 89.02 & 11.89 & 74.09\\
0.90 & Run 10 & 2,927 & 2,154 & 773 & 26.41 [24.58, 28.26] & 85.68 & 9.18 & 73.38\\
0.90 & Run 20 & 2,773 & 2,043 & 730 & 26.33 [24.47, 28.21] & 81.26 & 5.76 & 72.25\\
\midrule
0.95 & Any 5 & 2,925 & 2,147 & 778 & 26.60 [24.78, 28.45] & 85.40 & 9.13 & 73.11\\
0.95 & Any 10 & 2,836 & 2,085 & 751 & 26.48 [24.66, 28.36] & 82.94 & 7.16 & 72.56\\
0.95 & Any 20 & 2,740 & 2,021 & 719 & 26.24 [24.39, 28.16] & 80.39 & 5.02 & 72.09\\
0.95 & Run 5 & 2,882 & 2,116 & 766 & 26.58 [24.77, 28.46] & 84.17 & 8.18 & 72.80\\
0.95 & Run 10 & 2,747 & 2,020 & 727 & 26.47 [24.61, 28.38] & 80.35 & 5.18 & 71.87\\
0.95 & Run 20 & 2,581 & 1,907 & 674 & 26.11 [24.20, 28.07] & 75.86 & 1.49 & 70.96\\
\bottomrule
\end{tabular*}
\par\smallskip{\footnotesize\raggedright The original rule requires at least 10 positive binary frames. Any counts positive frames anywhere in the video. Run requires consecutive positive frames. Success and failure count accepted trajectories by replay outcome. Risk is the fraction of accepted trajectories that fail. Recall is the fraction of all 2,514 replay successes retained. Gap is visual acceptance minus replay success (pp). Risk, recall, and BA are percentages.\par}
\end{panel}

\term{Recomputing frame scores.} The original runs did not retain all unrounded frame scores. We rescored 1,212,500 frames from the stored generated videos on CPU with the original reward models, holding replay labels fixed. Binary counts differed from the original records on 40 trials (5 Object, 32 Goal, 3 Spatial). The counts differed by one frame in 39 trials and by two frames in the remaining trial. For each minimum total count (5, 10, 20), all 4,500 binary acceptance decisions agreed with those derived from the original counts. We could not verify individual scores or runs of consecutive frames against the originals. Excluding these 40 trials yielded risks of 26.79\% and 26.01\% under the original and strictest rules, respectively.

\term{Paired intervals.} All rules use the same 10,000 scene bootstrap draws as Appendix~\ref{app:stat}. Within each draw, we subtract the original risk from the risk under each alternative. Table~\ref{tab:suitegrid} compares the strictest rule with the original. Intervals are pointwise 95\% intervals without adjustment across rules.

\begin{panel}
\captionof{table}{Effect of requiring 20 consecutive scores above 0.95, by suite.}\label{tab:suitegrid}
\footnotesize\setlength{\tabcolsep}{3.2pt}\renewcommand{\arraystretch}{1.16}
\begin{tabular*}{\linewidth}{@{\extracolsep{\fill}}lrrrrrr@{}}
\toprule
& \multicolumn{2}{c}{Failures/accepted} & \multicolumn{2}{c}{Risk (\%)} & \multicolumn{1}{c}{Paired change (pp)} & Successes\\
\cmidrule(lr){2-3}\cmidrule(lr){4-5}
Suite & Original & Strict & Original & Strict & Difference [95\% CI] & lost\\
\midrule
Object & 236/1,085 & 231/1,077 & 21.75 & 21.45 & $-0.30$ [$-0.66$, $-0.01$] & 3\\
Goal & 425/1,422 & 312/1,081 & 29.89 & 28.86 & $-1.03$ [$-2.60$, $+0.54$] & 228\\
Spatial & 204/700 & 131/423 & 29.14 & 30.97 & $+1.83$ [$-0.95$, $+4.49$] & 204\\
\midrule
Pooled & 865/3,207 & 674/2,581 & 26.97 & 26.11 & $-0.86$ [$-1.73$, $-0.01$] & 435\\
\bottomrule
\end{tabular*}
\end{panel}

\term{Composition of the accepted set.} The strictest rule removed only eight sequences in Object but 277 in Spatial. Object, the lower-risk suite, consequently accounted for 41.73\% of acceptances, up from 33.83\%. To separate changes in suite-specific risk from changes in the suite mix, we weight the three risks under the strictest rule by the original shares of accepted sequences. We re-estimate those weights from the original rule's counts in each bootstrap draw.

The standardized risk under the strictest rule was 26.81\%. Of the $-0.86$ pp change in pooled risk, $-0.16$ pp (95\% CI $[-1.08,+0.76]$) corresponded to within-suite changes and $-0.70$ pp to changes in suite composition. This decomposition still allows the task mix within suites to vary. In Spatial, risk increased from 29.14\% to 30.97\%, illustrating the heterogeneity behind the pooled decrease.

\term{Post hoc holdout comparisons.} We used each of the 18 rules on unrounded scores as a standalone predictor on all 360 Goal and 400 Spatial holdout trials. Regression and voting retained the original visual screen and previously saved second-stage predictions. We computed BA on each full holdout. The highest observed BA among the 18 visual rules was 71.17\% on Goal (10 frames above 0.95 in total) and 70.76\% on Spatial (five consecutive frames above 0.80). We report these comparisons descriptively after label release and do not use them to select or validate a new threshold.

%% file: tables/03-accuracy.tex
\begin{panel}
\captionof{table}{Balanced accuracy (\%) on WoVR development sets against replay outcomes. All rows except the first require acceptance by both the reward model and the second-stage verifier. Dashes denote unevaluated conditions.}\label{tab:ba}
\par
\small
\setlength{\tabcolsep}{9pt}
\renewcommand{\arraystretch}{1.06}
\begin{tabular}{@{}lrrr@{}}
\toprule
Decision rule & Object (450) & Goal (270) & Spatial (300) \\
\midrule
Reward model alone & 81.8 & 75.7 & 71.2 \\
\midrule
Qwen3-VL, no examples & 80.2 & 74.4 & --- \\
Qwen3-VL, fixed examples & 81.7 & 75.3 & --- \\
GPT, no examples & 82.6 & 71.4 & --- \\
GPT, fixed examples & 86.2 & 77.9 & --- \\
GPT, retrieval & 88.4 & 81.0 & --- \\
\midrule
Distance-weighted voting & 85.0 & 83.3 & 75.2 \\
Task-specific logistic regression on actions & 86.9 & 82.4 & 70.3 \\
Visual classifier & 86.2 & 79.7 & 73.6 \\
\bottomrule
\end{tabular}
\end{panel}

%% file: tables/05-controls.tex
\begin{panel}
\captionof{table}{Balanced accuracy (\%) of standalone judges. The handwritten prompt includes ten observations from prior experience. The tool prompt supplies a classifier's estimated failure probability. Shuffling permutes example labels before rule induction.}\label{tab:controls}
\par
\small
\setlength{\tabcolsep}{10pt}
\renewcommand{\arraystretch}{1.04}
\begin{tabular}{@{}lrr@{}}
\toprule
Prompt & Object & Goal \\
\midrule
Qwen3-VL, no examples & 74.0 & 67.1 \\
Qwen3-VL, handwritten observations & 64.0 & 53.7 \\
Qwen3-VL, rules induced from original labels & 60.3 & 51.3 \\
Qwen3-VL, rules induced from shuffled labels & 64.8 & 48.4 \\
Qwen3-VL, classifier probability as tool input & 73.2 & 71.4 \\
\midrule
GPT, no examples & 81.3 & 69.0 \\
GPT, induced rules (Object only) & 73.4 & --- \\
GPT, fixed examples & 86.2 & 76.8 \\
\bottomrule
\end{tabular}
\end{panel}

%% file: figures/03-mechanisms.tex
\begin{panel}
\newcommand{\failurebar}[3]{#1 & \textcolor{#2}{\rule{\fpeval{#3*.185}mm}{2.8mm}}\quad #3\\[2pt]}
\begin{tabular}{@{}ll@{}}
\failurebar{Target fails to follow gripper on replay}{teal}{359}
\failurebar{Generated video omits collision displacement}{teal}{100}
\failurebar{Contact lost during transport}{teal}{90}
\failurebar{Release time or final position differs}{muted}{52}
\failurebar{Other discrepancies}{muted}{60}
\end{tabular}
\captionof{figure}{Exploratory AI annotations of the earliest discernible discrepancy in 661 video pairs. The first three categories account for 549 pairs (83.1\%). The 60 pairs labeled “other” include 10 involving the wrong object, 22 at the boundary of the success criterion, and 28 other cases. One AI annotator assessed each pair.}\label{fig:mech}
\end{panel}

%% file: sections/human-detail.tex
\section{Distribution and Agreement of Human Judgments}\label{app:human}

\begin{panel}
\captionof{table}{Round-1 predictions on the five-point scale and perceived completion in the generated video.}\label{tab:r1}
\setlength{\tabcolsep}{7pt}
\begin{tabular}{@{}llrrrrrrrr@{}}
\toprule
Observer & Replay & 1 & 2 & 3 & 4 & 5 & Complete & Incomplete & Uncertain\\
\midrule
A & Fail &6&2&0&11&101&114&6&0\\
A & Pass &0&0&0&5&75&80&0&0\\
B & Fail &16&1&7&2&94&95&8&17\\
B & Pass &1&2&4&0&73&74&0&6\\
C & Fail &7&4&1&16&92&115&4&1\\
C & Pass &1&0&1&5&73&80&0&0\\
\midrule
Researcher & Fail &13&15&3&34&55&115&5&0\\
Researcher & Pass &1&4&0&14&61&80&0&0\\
\bottomrule
\end{tabular}
\end{panel}

Among 120 replay failures, the researcher judged 115 tasks complete in the generated video but assigned the highest replay rating to only 55. This illustrates how the two judgments can differ. A single researcher cannot establish the effect of project familiarity.

Within-task AUC gives equal weight to 365 success--failure pairs sharing an instruction. Matching the source as well leaves 287 pairs, with AUCs of 0.566, 0.561, 0.582, and 0.697 for A, B, C, and the researcher. We stratified by the five sources crossed with replay outcome and resampled scenes with replacement within strata 20,000 times, keeping judgments of each trajectory together. The 95\% percentile intervals condition on these observers and exclude variation due to observer selection.

\begin{panel}
\captionof{table}{Earliest discernible discrepancy in round 2.}
\par\smallskip{\footnotesize\raggedright A majority requires two or more identical category choices. Three distinct responses count as unresolved and remain in the denominator.\par}
\setlength{\tabcolsep}{5pt}
\begin{tabular}{@{}llrrrrrrrrrr@{}}
\toprule
Observer & Replay & M1&M2&M3&M4&M5&M6&M7&N&U&Unresolved\\
\midrule
A & Fail &61&12&19&2&2&10&3&11&0&---\\
B & Fail &44&13&20&8&3&2&9&21&0&---\\
C & Fail &59&11&18&2&4&2&6&18&0&---\\
Majority & Fail &55&11&18&2&4&1&6&18&0&5\\
\midrule
A & Pass &0&1&1&2&0&5&1&70&0&---\\
B & Pass &0&0&0&2&0&2&0&76&0&---\\
C & Pass &0&0&1&0&0&0&1&78&0&---\\
Majority & Pass &0&0&1&0&0&1&0&76&0&2\\
\bottomrule
\end{tabular}
\end{panel}

M1--M3 denote failure of the target to follow the gripper on replay, initial displacement by contact, and loss of grasp during transport. M4--M7 denote differences in release timing or landing position, target identity, the boundary of task success, and other visible discrepancies. N denotes no visible discrepancy and U insufficient evidence. Among failures, M1--M3 accounted for 92/120 judgments by A (76.7\%, CI 69.2\%--83.3\%), 77/120 by B (64.2\%, 56.7\%--71.7\%), and 88/120 by C (73.3\%, 65.8\%--80.0\%).

A, B, and C reported specific discrepancies in 109, 99, and 102 failures and in 10, 4, and 2 successes, respectively. By majority vote, M1--M3 accounted for 84/120 failures (70.0\%, 95\% CI 62.5\%--77.5\%). Of the 60 failures unanimously given the highest rating in round 1 and flagged by all three in round 2, 52 fell into these categories.

\term{Early submissions.}
We counted submissions as early if playback had not reached the end or estimated coverage was below 90\%. Counts in round 1 were 169, 178, 198, and 182 for A, B, C, and the researcher. Round-2 counts were 190, 196, and 193 for A, B, and C. Among N responses, 75/81, 97/97, and 91/96 were early. The median furthest positions reached were 67.5\%, 55.0\%, and 56.3\% of video duration. N therefore indicates no discrepancy in the material viewed. Later events may have gone unseen, and predefined evidence options may have directed attention.

For all 60 failures described above, each observer reached or passed the frame in round 1 that they subsequently marked in round 2. Playback logs cannot establish that they inspected that frame closely.

\subsection{Where did observers disagree?}

On the five-point scale in round 1, all three observers agreed on 148 trials, exactly two agreed on 42, and all differed on 10. For A/B, A/C, and B/C, exact agreement counts were 158, 163, and 165, with linearly weighted Cohen's $\kappa$ of 0.306, 0.471, and 0.574. Among trials on which all three observers gave a rating of 4 or 5, all three subsequently identified discrepancies in 75/95 failures and 1/72 successes.

Across all round-2 responses, including N, all three agreed on 133 trials (66.5\%), exactly two on 60 (30.0\%), and all differed on seven (3.5\%). Unanimity was 64/120 for failures and 69/80 for successes. For A/B, A/C, and B/C, exact category agreement counts were 140, 161, and 158, with unweighted $\kappa$ of 0.583, 0.722, and 0.694. Grouping M1--M3 against all remaining categories yielded agreement counts of 177, 187, and 186 and $\kappa$ of 0.767, 0.869, and 0.856. The count of 133 uses all 200 trials. The 55 unanimous classifications in the main text refer only to the 98 trials on which all three identified a specific discrepancy.

\begin{panel}
\captionof{table}{Pairwise category counts for the independent observers.}
\par\smallskip{\footnotesize\raggedright Cell entries follow the order A/B, A/C, B/C. The first observer indexes rows and the second indexes columns. Each pair rated 200 trials. We omit the all-zero row and column for U.\par}
\footnotesize\setlength{\tabcolsep}{4pt}
\begin{tabular}{@{}lrrrrrrrr@{}}
\toprule
Category & M1&M2&M3&M4&M5&M6&M7&N\\
\midrule
M1&39/52/40&4/1/1&9/2/2&1/0/0&0/0/1&0/1/0&8/5/0&0/0/0\\
M2&1/1/3&9/10/10&1/0/0&0/1/0&0/0/0&1/0/0&0/0/0&1/1/0\\
M3&1/4/12&0/0/0&10/15/8&7/0/0&1/1/0&0/0/0&1/0/0&0/0/0\\
M4&0/0/1&0/0/0&0/1/8&1/1/0&0/0/0&1/0/0&0/0/0&2/2/1\\
M5&1/0/0&0/0/0&0/0/0&0/0/0&1/2/3&0/0/0&0/0/0&0/0/0\\
M6&0/0/0&0/0/0&0/1/0&1/0/1&0/0/0&1/1/0&0/0/0&13/13/3\\
M7&2/2/3&0/0/0&0/0/0&0/0/0&0/0/0&0/0/1&0/1/5&2/1/0\\
N&0/0/0&0/0/0&0/0/1&0/0/1&1/1/0&1/0/1&0/1/2&79/79/92\\
\bottomrule
\end{tabular}
\end{panel}

\term{Temporal agreement.}
Both members of A/B, A/C, and B/C localized discrepancies on 101, 102, and 99 trials. Median absolute frame differences were 5 (CI 4--6), 10.5 (9--13), and 14 (10.5--15.5), respectively. The proportions within five frames were 54/101 (53.5\%, CI 43.8\%--62.9\%), 26/102 (25.5\%, 17.5\%--34.0\%), and 12/99 (12.1\%, 6.1\%--18.8\%). When all three provided frames, the range was at most five frames in 9/98 trials (9.2\%, 4.0\%--15.2\%). Videos ran at 20 frames per second.

\term{Results by source.}
All three identified discrepancies in 34/36, 39/48, and 5/12 failures in WoVR Object, Goal, and Spatial, and 12/12 and 7/12 in OpenSora Object and Spatial. The last three groups are small and quotas affect pooled proportions. Requiring at least two observers to report any specific discrepancy, even if categories differ, yields 102/120 failures and 4/80 successes. The category majority rule requires agreement on the specific category.

\begin{panel}
\captionof{table}{Trial-level comparison with AI annotations from Appendix~\ref{app:ai}.}
\par\smallskip{\footnotesize\raggedright Rows index AI labels and columns index human labels. Each cell lists counts for A, B, and C on the same 84 WoVR Object and Goal failures.\par}
\footnotesize\setlength{\tabcolsep}{4pt}
\begin{tabular}{@{}lrrrrrrrr@{}}
\toprule
AI / human & M1&M2&M3&M4&M5&M6&M7&N\\
\midrule
M1&37/24/30&0/2/0&1/6/2&0/0/0&0/0/0&0/0/1&0/6/5&0/0/0\\
M2&3/2/3&10/9/10&0/2/0&0/0/0&0/0/0&0/0/0&0/0/0&0/0/0\\
M3&2/0/1&1/0/0&10/8/12&1/5/1&0/0/0&0/0/0&0/0/0&0/1/0\\
M4&0/0/0&0/0/0&2/0/2&1/2/1&0/0/0&2/2/0&0/0/0&4/5/6\\
M5&0/1/0&0/0/0&0/0/0&0/0/0&2/1/2&0/0/0&0/0/0&0/0/0\\
M6&0/0/0&0/0/0&0/0/1&0/0/0&0/0/0&2/0/0&0/0/0&1/3/2\\
M7&2/0/3&0/0/0&2/0/0&0/1/0&0/2/2&0/0/0&0/2/0&1/0/0\\
\bottomrule
\end{tabular}
\end{panel}

%% file: sections/followup.tex
\section{Goal Splits, Prompt Controls, and Held-Out Tests}\label{app:qwen}
\subsection{Development, pilot, and holdout sets}\label{sec:qwen}
Initial state indices 15--29, 30--39, and 40--49 define the development, pilot, and holdout sets, respectively. The pilot and holdout sets each contain 360 trajectories from disjoint initial states.

On the Goal development set, Qwen3.5 with reasoning enabled rejected all 182 candidates without examples. Shuffling outcome labels while keeping neighbor images and order fixed yielded 54.70\% BA. Fixed examples from the same task yielded 61.66\%, and correctly labeled neighbors yielded 69.10\%. Disabling reasoning with the same neighbors yielded 68.10\%. The difference with reasoning enabled was $+1.00$ pp (CI $[-5.85,7.94]$). Decoding also differed, so this comparison does not establish a consistent benefit from reasoning.

On the Goal pilot set (states 30--39), the model again rejected all candidates without examples. With correctly labeled neighbors, BA reached 67.40\%, below visual screening alone (70.57\%) and voting (81.62\%). These results informed the subsequent comparisons, so we treat them as pilot results only.

\begin{panel}
\captionof{table}{Qwen3.5-27B on development, pilot, and one-time holdout evaluations.}\label{tab:phases}
\par\smallskip{\footnotesize\raggedright BA is a percentage. AUC is within-task. Retries count candidates retried at least once. All unresolved outputs were truncated and scored as rejections. Reasoning was enabled unless marked off.\par}
\footnotesize\setlength{\tabcolsep}{4pt}
\begin{tabular}{@{}llrrrrrrr@{}}
\toprule
States & Prompt & BA & Caught & Lost & Successes/kept & AUC & Retries & Unresolved\\
\midrule
15--29 & No examples &50.00&64&118&0/0&0.529&2&0\\
& Neighbors &69.10&55&63&55/64&0.580&74&15\\
& Shuffled labels &54.70&53&97&21/32&0.502&87&18\\
& Fixed examples &61.66&38&67&51/77&0.602&80&10\\
& Neighbors (off) &68.10&25&40&78/117&0.573&0&0\\
\midrule
30--39 & No examples &50.00&88&175&0/0&0.561&6&0\\
& Neighbors &67.40&67&86&89/110&0.580&94&13\\
\midrule
40--49 & No examples &49.70&85&173&0/1&0.521&2&0\\
& Neighbors &66.44&69&91&82/99&0.680&100&17\\
\bottomrule
\end{tabular}
\end{panel}

The screen accepted 182/270, 263/360, and 259/360 trials in the three splits. A count of 0/0 denotes an empty retained set, for which the success rate is undefined. Development used one seed and the other splits used two.

The output limit was 16,000 tokens with reasoning and 3,000 without. We retried only invalid outputs, allowing at most four attempts in total. Holdout inference used temperature 0.6, nucleus sampling with $p=0.95$, and top-$k$ sampling with $k=20$. For ranking, we used confidence for predicted successes, its complement for predicted failures, and 0.5 for missing or invalid confidence. A separate Object retrieval run with reasoning had one truncated response in 319, also scored as a rejection.

\subsection{Holdout tests and scoring}
Relative to no examples, retrieval increased BA by 16.73 pp using unrounded scores. Within-task AUC increased from 0.521 to 0.680, a difference of 0.159 (95\% CI $[0.043,0.270]$).

\begin{panel}
\captionof{table}{Two families of prespecified comparisons on the Goal holdout.}\label{tab:goaltests}
\par\smallskip{\footnotesize\raggedright Differences are in BA (pp). Pointwise intervals are unadjusted. We apply Holm correction to each column of $p$-values separately within each family. The last three rows use Qwen3.5 with reasoning.\par}
\footnotesize\setlength{\tabcolsep}{5pt}
\begin{tabular}{@{}llrrr@{}}
\toprule
Method & Comparator & Difference [95\% CI] & $p_{\rm McN}$ & $p_{\rm flip}$\\
\midrule
Task-specific regression & Visual screen & $+9.3\ [4.5,14.0]$ &0.0125&0.0054\\
Action classifier & Visual screen & $+6.8\ [2.2,11.4]$ &0.0639&0.0156\\
Visual classifier & Visual screen & $+6.5\ [2.5,10.5]$ &0.0639&0.0120\\
Voting & Visual screen & $+9.1\ [4.5,13.7]$ &0.00812&0.0054\\
\midrule
Qwen3.5, retrieval & No examples & $+16.73\ [11.98,21.25]$ & $2.21\times10$\textsuperscript{--11}&0.00015\\
Qwen3.5, retrieval & Visual screen & $-3.41\ [-8.91,2.53]$ &0.0966&0.4231\\
Qwen3.5, retrieval & Voting & $-12.54\ [-17.41,-7.44]$ & $1.49\times10$\textsuperscript{--6}&0.00030\\
\bottomrule
\end{tabular}
\end{panel}

We used 2,000 paired scene bootstrap replicates and 20,000 scene sign flips, keeping all four trials per scene together. In the order of Table~\ref{tab:goal}, AUCs among all accepted candidates were 0.840, 0.806, 0.796, and 0.844 for the four conventional methods and 0.533 and 0.698 for the two reasoning conditions. Five-fold selection within the history chose reward features from 16 evenly spaced frames for the visual classifier. The action classifier uses a kernel on blockwise action features with regularization selected within the history.

\subsection{Pilot analysis of training data sources}\label{app:pilot}
We held the 360 Goal pilot trials fixed across training conditions. These cover states 30--39, nine tasks, two checkpoints, and two seeds. Because we used these trials for earlier diagnostics, we interpret the comparison as a sensitivity analysis. We first fit a single action model across tasks, varying only the source suite for the training data. We then fit a separate model for each Goal task.

\input{figures/05-transfer}

The pooled Object model scored 6.4 pp below the visual reward model alone. Training on Goal labels improved BA by 15.5 pp over direct transfer. Task-specific fitting added another 1.8 pp. On the 80 drawer-opening and plate-pushing trials, the visual model alone reached 69.9\% and the task-specific model reached 67.2\%. The aggregate gain did not extend to this subset.

%% file: figures/05-transfer.tex
\begin{panel}
\setlength{\unitlength}{1mm}
\begin{picture}(154,51)
\put(95,2){\makebox(0,0){Balanced accuracy (\%) with 95\% intervals}}
{\color{grid}\linethickness{.4pt}
\multiput(53,12)(12,0){8}{\line(0,1){35}}}
\newcommand{\tickmark}[1]{\put(\fpeval{53+2.4*(#1-55)},9){\makebox(0,0){#1}}}
\tickmark{55}\tickmark{60}\tickmark{65}\tickmark{70}
\tickmark{75}\tickmark{80}\tickmark{85}\tickmark{90}
\newcommand{\pointci}[6]{%
\put(0,#1){\begin{picture}(0,0)
  \put(0,0){\makebox(0,0)[l]{#2}}
  \color{#3}
  \linethickness{1pt}
  \put(\fpeval{53+2.4*(#5-55)},0){\line(1,0){\fpeval{2.4*(#6-#5)}}}
  \put(\fpeval{53+2.4*(#5-55)},-1.2){\line(0,1){2.4}}
  \put(\fpeval{53+2.4*(#6-55)},-1.2){\line(0,1){2.4}}
  \put(\fpeval{53+2.4*(#4-55)},0){\circle*{2.5}}
  \put(153,0){\makebox(0,0)[r]{\bfseries #4\%}}
\end{picture}}}
\pointci{44}{Reward model alone}{muted}{70.6}{65.7}{75.2}
\pointci{34}{Object labels, pooled}{rust}{64.2}{59.7}{68.8}
\pointci{24}{Goal labels, pooled}{teal}{79.7}{75.0}{83.9}
\pointci{14}{Goal labels, per task}{teal}{81.5}{76.4}{85.9}
\end{picture}
\captionof{figure}{Balanced accuracy on the same Goal trajectories. Neither pooled model uses task identifiers. Most of the gain comes from replacing Object training labels with Goal labels. Fitting a separate model per task yields a smaller additional gain.}\label{fig:transfer}
\end{panel}

%% file: sections/policy.tex
\newpage
\section{Selecting and Training Feedback Policies}\label{app:policy}
\subsection{Checkpoint selection using trajectory outcomes}

We selected one of two checkpoints for each of nine Goal tasks, ranking them using 540 trials from states 15--29 with two seeds. Regret is the difference in direct simulator success between the better checkpoint and the selected checkpoint. Tasks receive equal weight, and a tie assigns half the weight to each choice.

We scored each checkpoint on 30 trials per task. Reference rates for direct execution use all 50 initial states and both seeds, so the reference set overlaps the ranking sample.

\begin{panel}
\captionof{table}{Checkpoint selection regret. The last row assumes access to all replay outcomes.}\label{tab:choice}
\begin{tabular}{@{}lrr@{}}
\toprule
Ranking criterion & Suboptimal selections & Mean regret (pp)\\
\midrule
Visual acceptance & 1/9 & 2.2\\
Visual acceptance and task-specific regression & 3/9 & 10.2\\
Observed replay success & 3/9 & 10.2\\
\bottomrule
\end{tabular}
\end{panel}
Even replacing predictions with observed replay outcomes did not reduce average regret. The choice of evaluation target itself affects checkpoint selection.

\subsection{Behavior cloning with matched sample sizes}\label{sec:bc}
On the Object development set, GPT with retrieval retained 273 of 319 visually accepted sequences. We trained a small visual behavior cloning policy on these 273 trajectories and a control policy on an equally sized stratified random sample from the same accepted set. We matched sample counts within each of 28 nonempty task and source-policy combinations, holding training set size fixed across selection methods.

For each seed, both policies started from identical parameters and used only generated images, task identity, progress, and corresponding actions. We divided each trajectory into 30 eight-step chunks and trained for 2,000 updates with batch size 64. Training excluded simulator states, replay images, and replay labels. We evaluated on 200 Object scenes from states 30--49. Policies acted on simulator images every eight steps for up to 240 steps. Success required satisfying the task criterion at least once.

\begin{panel}
\captionof{table}{Behavior cloning on Object.}\label{tab:bc}
\par\smallskip{\footnotesize\raggedright Each row pairs the same scenes. Differences are filtered minus stratified random in percentage points. The pooled row combines three seeds over the same 200 distinct scenes.\par}
\setlength{\tabcolsep}{6pt}
\begin{tabular}{@{}lrrrrr@{}}
\toprule
Seed & Random & Filtered & Random only & Filtered only & Difference (pp)\\
\midrule
121 &118/200&148/200&25&55&$+15.0$\\
122 &138/200&135/200&20&17&$-1.5$\\
123 &142/200&144/200&19&21&$+1.0$\\
\midrule
Pooled &398/600&427/600&64&93&$+4.83$\\
\bottomrule
\end{tabular}
\end{panel}

\input{figures/07-seeds}

\term{One training run accounts for the pooled gain.}
Across runs, success increased from 66.33\% to 71.17\%. Seed 121 contributed 30 additional successes, while the other two runs together lost one. Effects also varied by task. Success rose from 11/60 to 26/60 on task 3 and fell from 60/60 to 53/60 on task 8.

The random samples contained 224, 221, and 222 replay successes, compared with 237 in the fixed filtered set. They shared 246, 245, and 248 trajectories with that set. The intervals in Figure~\ref{fig:seeds} condition on the six trained policies and use 2,000 paired scene bootstrap replicates, retaining all seeds for a sampled scene. They exclude variation from retraining and resampling training data. Sampling and training shared a seed, so their contributions cannot be separated. This small experiment suggests a possible downstream benefit but does not establish its stability.

%% file: figures/07-seeds.tex
\begin{panel}%
\setlength{\unitlength}{1mm}%
\begin{picture}(148,43)%
{\color{grid}\linethickness{.4pt}\multiput(28,8)(13,0){8}{\line(0,1){33}}}%
{\color{ink}\linethickness{.7pt}\put(54,8){\line(0,1){33}}}%
\newcommand{\sdtick}[2]{\put(#1,4){\makebox(0,0){#2}}}%
\sdtick{28}{$-10$}\sdtick{41}{$-5$}\sdtick{54}{0}\sdtick{67}{5}\sdtick{80}{10}\sdtick{93}{15}\sdtick{106}{20}\sdtick{119}{25}%
\newcommand{\sdpoint}[6]{%
\put(0,#1){\begin{picture}(0,0)%
\put(0,0){\makebox(0,0)[l]{#2}}%
\color{#3}\linethickness{1.0pt}%
\put(\fpeval{54+2.6*(#5)},0){\line(1,0){\fpeval{2.6*(#6-(#5))}}}%
\put(\fpeval{54+2.6*(#5)},-1.1){\line(0,1){2.2}}%
\put(\fpeval{54+2.6*(#6)},-1.1){\line(0,1){2.2}}%
\put(\fpeval{54+2.6*(#4)},0){\circle*{2.4}}%
\put(142,0){\makebox(0,0)[r]{$#4$}}%
\end{picture}}}%
\sdpoint{38}{Seed 121}{teal}{+15.0}{6.0}{23.0}%
\sdpoint{30}{Seed 122}{rust}{-1.5}{-7.5}{5.0}%
\sdpoint{22}{Seed 123}{teal}{+1.0}{-5.5}{7.0}%
\sdpoint{12}{Pooled}{ink}{+4.83}{0.83}{8.67}%
\end{picture}%

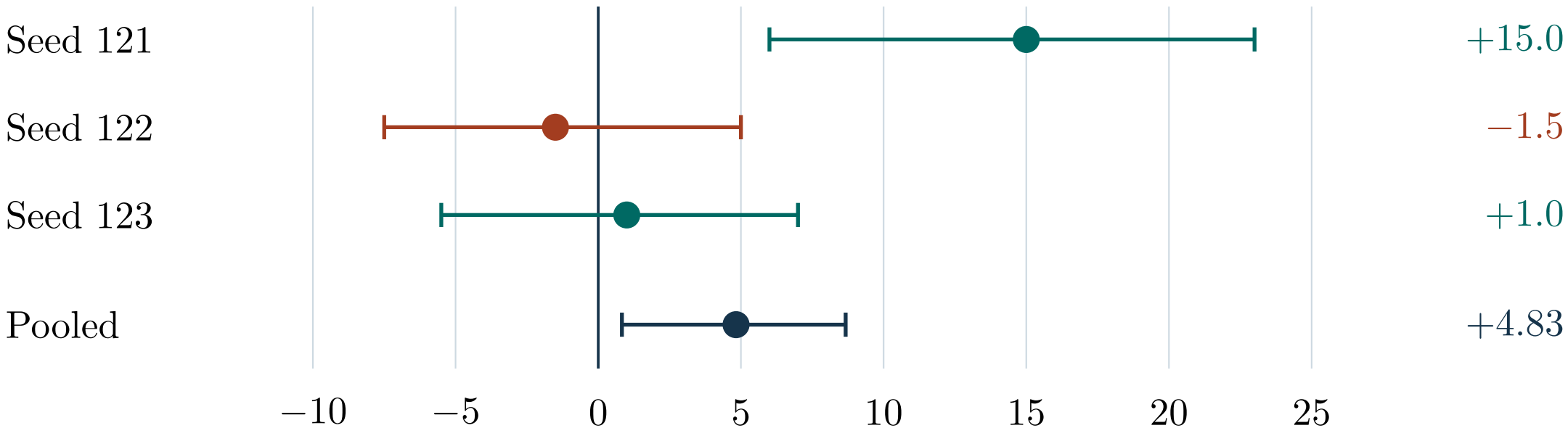
\captionof{figure}{Change in closed-loop success rate (filtered minus randomly sampled training data, in percentage points). Bars show 95\% paired bootstrap intervals across scenes, holding the trained policies fixed. Among individual seeds, only seed 121 has an interval entirely above zero. The pooled interval also excludes zero ($+4.83$ points, 95\% CI $[0.83, 8.67]$).}\label{fig:seeds}
\end{panel}

%% file: references.tex
\phantomsection
\addcontentsline{toc}{section}{References}
\begingroup\small\footnotesize\linespread{1.07}\selectfont

\endgroup